\documentclass[10pt,twocolumn,letterpaper]{article}
\usepackage[pagenumbers]{cvpr}
\usepackage{natbib}

\usepackage{amsmath}
\usepackage{amssymb}
\usepackage{graphicx}
\usepackage{float}
\usepackage{algorithm}
\usepackage[noend]{algpseudocode}
\usepackage{booktabs}
\usepackage{wrapfig}
\usepackage{caption}
\usepackage{needspace}
\usepackage{placeins}
\usepackage{array}
\usepackage{tabularx}
\usepackage{microtype}
\usepackage{url}

\usepackage[pagebackref]{hyperref}
\graphicspath{{figures/}}

\hypersetup{
  pdftitle={TrussOrbit: Edge-Orbit Sequence Modeling for Truss Metamaterial Inverse Design},
  pdfauthor={Jingyu Wu, Qibiao Li, Tengyu Luo, Youcheng Cai, Ligang Liu},
  pdfsubject={Preprint},
  colorlinks=true,
  linkcolor=blue!55!black,
  citecolor=green!45!black,
  urlcolor=blue!60!black
}

\title{TrussOrbit: Edge-Orbit Sequence Modeling for Truss Metamaterial Inverse Design}
\author{Jingyu Wu\textsuperscript{*}\quad Qibiao Li\textsuperscript{*}\quad Tengyu Luo\quad Youcheng Cai\textsuperscript{\ensuremath{\dagger}}\quad Ligang Liu\\[3pt]\normalsize\textsuperscript{*}Equal contribution\qquad\textsuperscript{\ensuremath{\dagger}}Corresponding author\\[2pt]\normalsize\textit{Preprint}}
\date{}

\begin{document}

\maketitle

\begin{abstract}
Inverse design of periodic truss metamaterials maps a target mechanical response to diverse, physically valid unit-cell topologies. Existing sequence representations repeat symmetry-equivalent elements, whereas paired supervision overlooks multiple valid structures matching the same stiffness target. We present TrussOrbit, a structural language model conditioned on nine effective-stiffness components for periodic truss metamaterial inverse design. Its Edge Orbit Truss Representation (EOTR) encodes node geometry and strut connectivity through Pmmm symmetry orbits, shortening autoregressive sequences and lowering invalid generation. A unified data pipeline consolidates four public sources into 1.49 million canonical structures relabeled under a common finite-element protocol. Setwise Marginal Credit Optimization (SMCO) assigns sequence-level marginal credit across fixed-size candidate groups using stiffness-matching and binary validity feedback. On the unified benchmark, TrussOrbit covers 100\% of the canonical dataset, accelerates single-pass generation by more than sixfold over the fastest external baseline, and achieves leading stiffness-matching accuracy and structural validity among compared models under the same inference-time budget. Ablations confirm that EOTR and SMCO jointly improve structural validity and stiffness-matching accuracy over supervised fine-tuning. The code will be made publicly available upon acceptance.
\end{abstract}

\section{Introduction}
\label{sec:introduction}

Mechanical metamaterials obtain programmable macroscopic properties through microstructural design. Periodic truss networks offer a design space for lightweight load-bearing structures, energy absorption, vibration control, and biomechanical systems~\citep{bastek2022inverting,zheng2023unifying,maurizi2025graphmetamat}. Truss inverse design maps a target mechanical response to a periodic unit cell, providing a promising route from desired functionality to realizable material architectures. Nevertheless, this is a non-trivial inverse problem.

\begin{figure}[t]
\centering
\includegraphics[width=\linewidth]{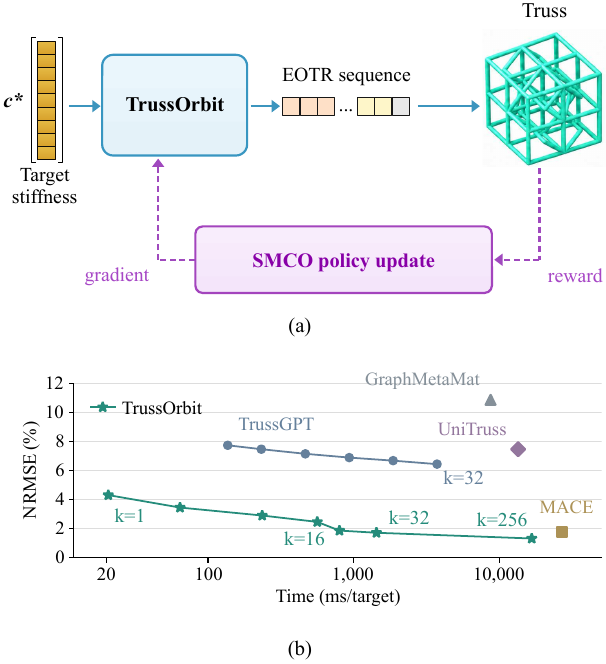}
\caption{\textbf{(a)} \textbf{TrussOrbit} generates $k$ periodic-truss candidates per target stiffness $\mathbf c^\star$ via \textbf{Edge Orbit Truss Representation (EOTR)} and \textbf{Setwise Marginal Credit Optimization (SMCO)}. \textbf{(b)} Normalized root mean square error (NRMSE) vs.\ time: both TrussOrbit and TrussGPT include finite-element method (FEM) evaluation for $k>1$ (Table~\ref{tab:inverse-design}); TrussOrbit outperforms baselines under the same inference-time budget.}
\label{fig:trussorbit-teaser}
\end{figure}

Existing approaches use simulation-based optimization, neural surrogates, and learning-based generation. Simulation-based methods repeatedly evaluate candidate structures for each target~\citep{dosreis2022homogenization}. Neural surrogates reduce the cost of evaluating candidates during optimization~\citep{maurizi2022buckling}, while generative models support direct sampling or latent-space search~\citep{bastek2022inverting,zheng2023unifying,maurizi2025graphmetamat}. Autoregressive models such as TrussGPT~\citep{lin2026trussgpt} generate structural token sequences conditioned on target mechanical properties. TrussGPT uses two learned networks for structure generation, an autoregressive designer and a tokenizer decoder, within a fixed 15-candidate-node octant template. Mirror symmetry recovers the full cell. Expanding the design space beyond a fixed node template calls for compact sequences that support variable node counts, coordinates, and connectivity. In addition, likelihood training fits individual structure--property pairs without directly optimizing the stiffness matching and validity of candidate groups.

Our core idea is to represent variable Pmmm trusses through node and edge orbits. The model generates representative node coordinates and edge connections, and deterministic symmetry operations recover the full cell. This representation supports variable node layouts, while setwise physical feedback supervises multiple candidates for each stiffness target. Realizing this idea presents three challenges: (1) the representation must encode variable node geometry, connectivity, and periodic symmetry in a compact, consistent, and recoverable form; (2) learning must assign meaningful credit to individual candidates according to their contribution to the group's stiffness matching and validity; and (3) heterogeneous truss datasets must be reconciled across structural conventions and relabeled under a common finite-element protocol to provide a unified training corpus.

To address these challenges, our goal is to obtain multiple valid, topologically distinct structures with sufficiently low stiffness error for the same stiffness target within a fixed generation budget. We propose \textbf{TrussOrbit}, an edge-orbit approach to periodic truss inverse design. TrussOrbit uses \textbf{Edge Orbit Truss Representation (EOTR)} to encode one representative per node and edge orbit with quantized node coordinates. A single autoregressive network generates sequences with variable node-orbit counts, representative coordinates, and edge connections. Deterministic symmetry operations expand these into full Pmmm cells with vertex coordinates on a 1,025-level grid per axis (Q1025). To learn from multiple candidates, \textbf{Setwise Marginal Credit Optimization (SMCO)} evaluates fixed-size groups with stiffness-matching and binary validity rewards, sets one candidate's stiffness-matching and validity scores to zero while keeping the remaining candidates and group size unchanged, and assigns credit from the resulting group-reward difference. This brings physical feedback from multiple alternatives into sequence-level policy optimization. Using EOTR as the shared interface, a unified data pipeline canonicalizes and deduplicates public truss sources and recomputes their properties under a common finite-element protocol. On this unified benchmark, single-candidate TrussOrbit reduces normalized root mean square error (NRMSE) by 42.3\% relative to UniTruss and generates candidates $6.6\times$ as fast as TrussGPT, the fastest external baseline. Figure~\ref{fig:trussorbit-teaser} summarizes the TrussOrbit inverse-design framework and shows its accuracy advantage over existing baselines under the same inference-time budget.

\begingroup
\setlength{\parskip}{0pt}
Our contributions are:
\begin{enumerate}[topsep=3pt,partopsep=0pt,parsep=0pt,itemsep=0pt]
\item We propose \textbf{TrussOrbit}, whose \textbf{EOTR} serializes variable Pmmm node and edge orbits on a Q1025 grid for single-network autoregressive generation and deterministic symmetry reconstruction, shortening sequences and lowering invalid generation under shared Pmmm expansion.
\item We propose \textbf{SMCO}, which assigns sequence-level marginal credit within fixed-size candidate groups using physical property matching and validity, improving both single-candidate and best-of-$k$ performance over supervised fine-tuning (SFT).
\end{enumerate}
\endgroup

\section{Related work}
\label{sec:related-work}

\subsection{Inverse design of truss metamaterials}

Truss inverse design uses homogenization, surrogates, and generative search across implicit fields, Voronoi cells, and struts~\citep{zheng2021auxetic,dosreis2022homogenization,deng2022nonlinear,maurizi2022buckling,wang2022ihgan,zheng2023voronoi,dosreis2024strut}. \citet{zheng2026diffumeta} tokenize implicit-equation terms for periodic shell isosurfaces without node or strut records. Topology posteriors and graph latent models handle variable connectivity~\citep{bastek2022inverting,kim2024graphlatent}. UniTruss~\citep{zheng2023unifying} and \citet{abumualla2025curved} represent a symmetry-reduced region with constrained node displacements and reconstruct the full cell by reflection, while TrussGPT pairs an autoregressive designer with a learned graph-tokenizer decoder on a fixed 15-candidate-node octant template~\citep{lin2026trussgpt}. Other studies examine nonlinear, piezoelectric, and multimaterial responses~\citep{ha2023rapid,sharma2025piezoelectric,frey2025multimaterial}. EOTR serializes variable Q1025 node-orbit coordinates and edge orbits (source orbit, target orbit, and relative Pmmm operation) under unified finite-element method (FEM) labels.

\subsection{Generative models for inverse design}

Generative inverse design models structure distributions conditioned on target responses via conditional latent models, normalizing flows~\citep{ma2019probabilistic,yang2023normalizingflow}, bandgap-targeted conditional variational autoencoders (VAEs)~\citep{tran2025bandgap}, and UniMate's mechanical diffusion~\citep{zhan2025unimate}. GraphMetaMat pairs autoregressive graph generation with physical feedback~\citep{maurizi2025graphmetamat}, graph-latent diffusion supports curved cellular structures~\citep{abumualla2025curved}, and structural-sequence or physics-guided generators link sampled designs to responses~\citep{li2026metaseq,wang2026cgan,xue2025mind}. TrussOrbit conditions discrete orbit sequences on a continuous stiffness prefix, separating property inputs from the structural vocabulary and sharing one decoder across the imported Pmmm datasets.

\subsection{Multiplicity in inverse design}

Multiple structures can realize similar responses. Invertible networks, diversity-regularized generation, and diffusion posterior methods sample alternatives across general~\citep{ardizzone2019inn,heyraninobari2021pcdgan,chung2023dps,cardoso2024mcgddm} and mechanical inverse design~\citep{bastek2022inverting,bastek2023videodiffusion,nakarmi2025cellular,zheng2026diffumeta}, while photonic design uses mixture-density and conditional models~\citep{unni2020mdn,yeung2021global,dai2022structuralcolor}. Multiplicity thus motivates evaluating both target-response accuracy and structural alternatives. Multi-sample policy objectives connect training to inference budgets~\citep{tang2025inference,walder2025pkpo}, and Set-Level Policy Optimization (SetPO) assigns marginal credit for set diversity~\citep{li2026setpo}. EOTR represents alternative structures, whereas SMCO applies marginal credit to physical matching and validity through null-slot comparisons that retain the candidate budget.

\section{Preliminaries}
\label{sec:preliminaries}

\subsection{Truss representation}
\label{sec:base-representation}

A periodic truss unit cell is represented by $\mathcal T=(V,\mathcal E,X)$, where $V=\{v_i\}_{i=1}^{|V|}$ is its node set, $\mathcal E$ is a set of undirected node pairs defining struts, and $X\in[0,1]^{|V|\times3}$ contains normalized node coordinates. In the Pmmm domain, coordinate reflections relate symmetry-equivalent nodes and struts. Applying the symmetry operations to one representative generates its orbit, with coincident images merged. Periodic assembly identifies lattice-equivalent entities on the cell boundary.

Under linear elasticity, the effective stiffness of a Pmmm truss has nine independent components in Voigt notation~\citep{zheng2023unifying}. We collect them in
\begin{equation}
\mathbf c(\mathcal T)=(C_{11},C_{22},C_{33},C_{12},C_{13},C_{23},C_{44},C_{55},C_{66})\in\mathbb R^9.
\label{eq:stiffness-vector}
\end{equation}
Here $C_{ab}$ denotes entry $(a,b)$ of the effective stiffness matrix, and $\mathbf c^\star$ denotes an input target. This component order is fixed throughout conditioning and evaluation. Supplementary Material Section~\ref{app:solver} gives the full matrix, periodic weighting, radius calculation, and stiffness extraction.

\subsection{Autoregressive modeling}
\label{sec:ar}

Let $\mathbf s=(s_1,\ldots,s_L)$ be a token sequence with length $L$, including its end marker, and let $s_t\in\mathcal V$ belong to a discrete vocabulary $\mathcal V$. For condition $\mathbf c$, an autoregressive model with parameters $\theta$ factorizes the sequence probability as
\begin{equation}
p_\theta(\mathbf s\mid\mathbf c)=\prod_{t=1}^{L}p_\theta(s_t\mid\mathbf s_{<t},\mathbf c),\; \mathbf s_{<t}=(s_1,\ldots,s_{t-1}).
\label{eq:conditional-factorization}
\end{equation}
For sample $i$, the sequence and its length are denoted by $\mathbf s_i$ and $L_i$. Likelihood training predicts each token from its observed prefix, whereas inference extends a sampled prefix. Omitting $\mathbf c$ gives the unconditional model. This autoregressive formulation underlies decoder-only language models and structural sequence generation~\citep{lin2026trussgpt}; the next section specifies the truss tokens and stiffness interface.

\section{Method}
\label{sec:method}

\begin{figure*}[t]
\centering
\includegraphics[width=\linewidth]{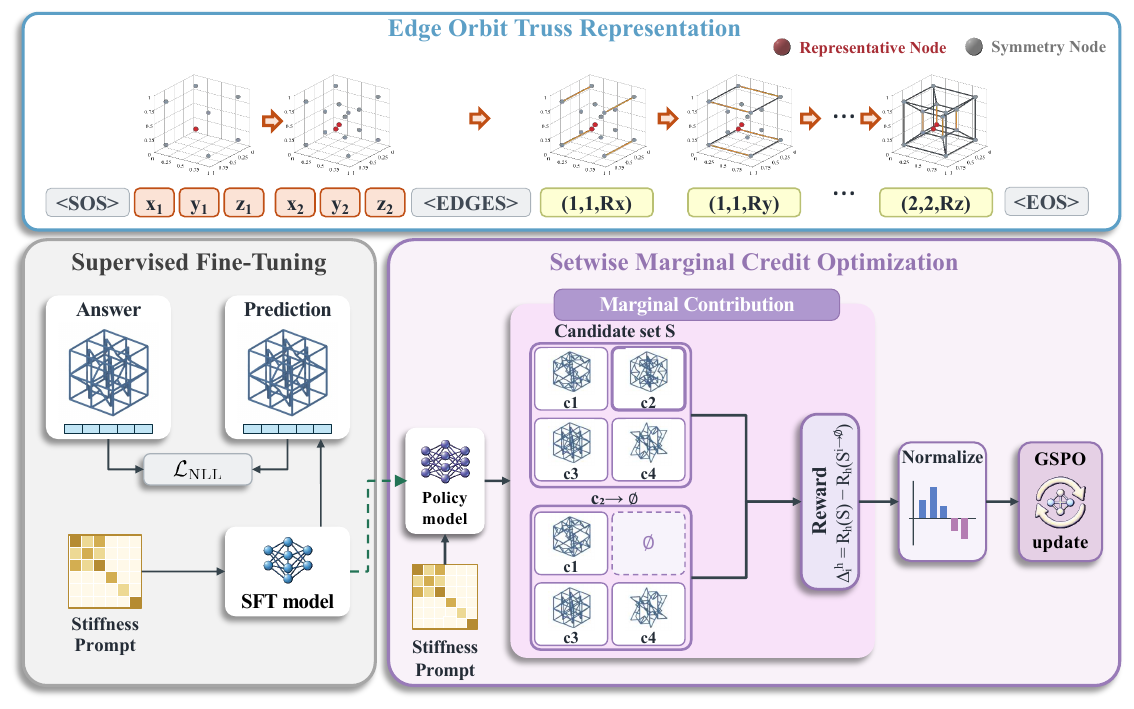}
\caption{TrussOrbit overview. EOTR encodes each node-orbit representative as three coordinate tokens $(x_i,y_i,z_i)$ and each displayed edge-orbit triple, whose reflection label indexes operation $h$, as the two-token pair $(U_i,\mathrm{VGH}_{j,h})$ in Equation~\ref{eq:eotr} before symmetry expansion. SFT minimizes negative log-likelihood. In SMCO, $c_i=(\mathbf s_i,\mathcal T_i)$ is decoded candidate $i$, $S_{i\to\varnothing}$ denotes the fixed-cardinality group $\mathcal S^{0,i}$ with $q_i=v_i^{\mathrm{val}}=0$, and $\Delta_i^h$ denotes the reward-difference credit $\Delta_i^{(h)}$ (Equation~\ref{eq:marginal}) for normalized GSPO updates.}
\label{fig:trussorbit-pipeline}
\end{figure*}

TrussOrbit is the complete EOTR model trained with structure pretraining, SFT, and SMCO, labeled SFT+SMCO in ablations. EOTR encodes periodic trusses as sequences of node and edge orbits. A stiffness conditioner maps the target stiffness vector to continuous prefix embeddings for autoregressive generation, and symmetry expansion reconstructs the full structure. SMCO uses FEM feedback to assign sequence-level credit within fixed-size candidate groups according to stiffness matching and physical validity. The TrussOrbit dataset unifies public truss sources through EOTR canonicalization, deduplication, and stiffness relabeling under a common FEM protocol. Figure~\ref{fig:trussorbit-pipeline} illustrates EOTR and the SFT and SMCO stages.

\subsection{Problem formulation}
\label{sec:problem}

Let $\mathcal S_{\mathrm{Pmmm}}$ denote the set of periodically connected Pmmm trusses whose FEM stiffness evaluation succeeds under the fixed material and density settings of Section~\ref{sec:setup}. Let $d$ be a nonnegative discrepancy function on pairs of nine-component stiffness vectors. The inverse-design objective is
\begin{equation}
\mathcal T^\star\in\operatorname*{arg\,min}_{\mathcal T\in\mathcal S_{\mathrm{Pmmm}}}d\!\left(\mathbf c(\mathcal T),\mathbf c^\star\right).
\label{eq:inverse-design}
\end{equation}
Here $\mathcal T^\star$ denotes any minimizer in $\mathcal S_{\mathrm{Pmmm}}$, and $\operatorname*{arg\,min}$ denotes the set of minimizers. Multiple geometries and topologies can yield similar target stiffness~\citep{bastek2022inverting,zheng2023unifying}. We therefore learn a conditional sequence distribution, sample candidate structures, and evaluate their stiffness and validity with FEM; returned candidates are assessed by their achieved discrepancy.

\subsection{Edge Orbit Truss Representation}
\label{sec:eotr}

Serializing every node and strut repeats symmetry-related information and lengthens generation. \textbf{Edge Orbit Truss Representation (EOTR)} stores one representative per node and strut orbit, then reconstructs the full Pmmm cell through symmetry operations. Shared canonical keys make the encoding independent of input node labels and edge-list order.

Let $\bar V=\{\bar v_i\}_{i=1}^{N_v}$ be the ordered node-orbit representatives, where each $\bar v_i$ contains a representative node's coordinates. Each representative uses three coordinate tokens in $(x,y,z)$ order on the shared 1,025-point grid $\{j/1024:j=0,\ldots,1024\}$. Let $g_h$, $h=0,\ldots,7$, denote the eight Pmmm point-group operations after quotienting out periodic translation.

For each of the $N_e$ edge orbits, record $m$ uses two tokens: $U_{i_m}$ encodes the source node-orbit index $i_m$, and $\mathrm{VGH}_{j_m,h_m}$ jointly encodes the target node-orbit index $j_m$ and the relative symmetry-operation index $h_m$. They specify the strut from $\bar v_{i_m}$ to $g_{h_m}(\bar v_{j_m})$. Applying all operations recovers its edge orbit. The serialized representation is
\begin{equation}
\begin{aligned}
\operatorname{EOTR}(\mathcal T)=[&\langle\mathrm{SOS}\rangle,\bar v_1,\ldots,\bar v_{N_v},\langle\mathrm{EDGES}\rangle,\\
& (U_{i_m},\mathrm{VGH}_{j_m,h_m})_{m=1}^{N_e},\langle\mathrm{EOS}\rangle].
\end{aligned}
\label{eq:eotr}
\end{equation}
The special token $\langle\mathrm{SOS}\rangle$ (start of sequence) begins the truss sequence; $\langle\mathrm{EDGES}\rangle$ separates node coordinates from edge-orbit records; and $\langle\mathrm{EOS}\rangle$ (end of sequence) marks completion and terminates generation. Each node-orbit representative contributes three coordinate tokens and each edge orbit contributes two tokens, giving $L_{\mathrm{EOTR}}=3N_v+2N_e+3$, including the three markers. This length is independent of the number of symmetry-related struts reconstructed in the full cell. Canonical ordering makes equivalent input node labels and edge-list permutations map to the same sequence. Supplementary Material Section~\ref{app:data} details canonicalization and the codec.

\subsection{Setwise Marginal Credit Optimization}
\label{sec:smco}

Likelihood training supervises individual structures, whereas inverse design benefits from several candidates that match the same target. Inspired by SetPO's marginal set-credit principle~\citep{li2026setpo}, \textbf{SMCO} evaluates physical quality across a candidate group and assigns each sequence credit for its contribution. For target $\mathbf c^\star$, the frozen old policy $p_{\theta_{\mathrm{old}}}$ independently samples $k$ sequences, giving $\mathcal S=((\mathbf s_i,\mathcal T_i))_{i=1}^{k}$ after decoding. Repeated outputs and failures retain their slots. The reward is permutation-invariant and scores the candidate set as a whole; recomputing the group reward after setting one candidate's quality and validity scores to zero identifies that sequence's marginal contribution without changing the remaining candidates or the group size. This separates group-level design quality from the per-sequence policy update.

\paragraph{Physical set rewards.}
We reward both a close stiffness match and a high fraction of usable candidates. Let $v_i^{\mathrm{val}}\in\{0,1\}$ indicate successful parsing, structural checks, and FEM evaluation. For valid candidates, define $q_i=\exp(-\operatorname{NRMSE}^{\mathrm{RL}}_i/\tau_u)$ with $\tau_u>0$; failures receive $q_i=0$. The reinforcement-learning (RL) error uses component-wise training-set 5th--95th percentile widths, while evaluation uses max--min ranges (Supplementary Material Section~\ref{app:metrics}). The set rewards are
\begin{equation}
\begin{gathered}
R_{\mathrm{fit}}(\mathcal S)=\tau_b\log\!\left[\frac1k\sum_{i=1}^{k}e^{q_i/\tau_b}\right],\\
 R_{\mathrm{val}}(\mathcal S)=\frac1k\sum_{i=1}^{k}v_i^{\mathrm{val}},\quad \tau_b>0.
\label{eq:set-rewards}
\end{gathered}
\end{equation}
As $\tau_b\to0$, the fit reward approaches the group's largest quality score, linking it to multi-sample inference~\citep{tang2025inference,walder2025pkpo}. At finite temperature it smoothly shares sensitivity across high-quality candidates. The validity reward counts all requested slots, including failed decodes in its denominator, so groups receive a lower validity score when generation failures increase.

\paragraph{Fixed-cardinality credit.}
To translate group rewards into candidate credit, we set slot $i$'s quality and validity scores to zero ($q_i=v_i^{\mathrm{val}}=0$) while keeping the remaining $k-1$ candidates unchanged, forming $\mathcal S^{0,i}$. This retains $k$ slots and the same reward denominators, unlike deletion-based diversity credit~\citep{li2026setpo}. The difference between the original and score-zeroed group rewards assigns sequence $i$'s marginal contribution:
\begin{equation}
\Delta_i^{(h)}=R_h(\mathcal S)-R_h(\mathcal S^{0,i}),\quad h\in\{\mathrm{fit},\mathrm{val}\}.
\label{eq:marginal}
\end{equation}
Recomputing the group reward with one candidate's scores set to zero reuses the original FEM results without additional decoding or FEM solves. A candidate receives positive credit only when its presence raises the corresponding set reward relative to a null slot. Supplementary Material Section~\ref{app:smco} gives the exact margins, duplicate behavior, and raw on-policy credit identity.

\paragraph{Group-normalized advantages.}
To balance the two credit channels and center the learning signal, normalize each within the target group, combine them, and normalize once more. For $\mathbf z\in\mathbb R^k$, define
\[
\mathcal N_i(\mathbf z)=\frac{z_i-\operatorname{mean}(\mathbf z)}{\operatorname{std}(\mathbf z)+\varepsilon_A},
\]
where $\operatorname{std}$ uses population variance and $\varepsilon_A>0$. With validity weight $\lambda_{\mathrm{val}}\ge0$, separate channel normalization~\citep{liu2026gdpo} gives
\begin{equation}
\begin{gathered}
A_i^{(h)}=\mathcal N_i(\boldsymbol\Delta^{(h)}),\\
 \widetilde A_i=A_i^{(\mathrm{fit})}+\lambda_{\mathrm{val}}A_i^{(\mathrm{val})},\quad \widehat A_i^{\mathrm{set}}=\mathcal N_i(\widetilde{\mathbf A}).
\label{eq:set-advantage}
\end{gathered}
\end{equation}
The vectors collect the corresponding $k$ scalars; constant channels yield zero advantage. Separate normalization lets the validity weight control the contribution of that channel without depending on the raw units of either reward. Each $\widehat A_i^{\mathrm{set}}$ drives one length-normalized sequence-ratio update in Section~\ref{sec:training}; the update shares the resulting advantage across the sequence and clips its ratio once. Supplementary Material Section~\ref{app:smco} details the normalized surrogate and its relation to raw marginal credit.

\subsection{Architecture}
\label{sec:architecture}

Following TrussGPT~\citep{lin2026trussgpt}, we use a Generative Pre-trained Transformer (GPT)-style decoder-only Transformer~\citep{radford2018improving,vaswani2017attention} to generate EOTR sequences. The decoder has 16 Transformer blocks, 16 masked self-attention heads per block, and a hidden size of 1,024; each block also contains a position-wise feed-forward network, residual connections, and normalization. Causal attention conditions each token on preceding structural tokens and, for stiffness-conditioned generation, the nine continuous prefix embeddings produced by the shared conditioner in Section~\ref{sec:training}. A vocabulary projection and softmax produce next-token probabilities, while the same structural-token decoder serves unconditional pretraining and conditional generation. Supplementary Material Section~\ref{app:settings} gives the implementation settings.

\subsection{Dataset}
\label{sec:dataset}

We combine Pmmm-compatible structures from UniTruss, TrussGPT, GraphMetaMat, and PiezoTruss~\citep{zheng2023unifying,lin2026trussgpt,maurizi2025graphmetamat,sharma2025piezoelectric}; the two TrussGPT collections form five input collections across these four sources. Validity filtering leaves 3,362,319 records, and global exact-EOTR deduplication yields 1,492,505 canonical structures with nine stiffness components relabeled under the common ae108 finite-element library protocol~\citep{mechanics2020ae108}. Four-round Weisfeiler--Lehman (WL4) signatures~\citep{shervashidze2011weisfeiler} group these structures into 452,791 families, each assigned wholly to one split: 1,336,666 training, 86,577 validation, and 69,262 test structures. Supplementary Material Section~\ref{app:data} reports source-level filtering, deduplication, and structural coverage; Supplementary Material Section~\ref{app:solver} specifies the FEM settings.

\subsection{Training objective}
\label{sec:training}

For stiffness conditioning, we standardize each target component as $\widetilde c_j=(c_j-\mu_j)/\sigma_j$, $j=1,\ldots,9$, using the frozen training-set mean $\mu_j$ and standard deviation $\sigma_j>0$. A component embedding layer and self-attention encoder~\citep{vaswani2017attention} map the standardized vector to nine continuous prefix embeddings, prepended to the EOTR token embeddings~\citep{lester2021power}. Training and inference share this conditioner; the EOTR vocabulary contains structural tokens only.

We train TrussOrbit through structure pretraining, stiffness-conditioned SFT, and SMCO. SFT minimizes next-token negative log-likelihood (NLL) over $N_{\mathrm{SFT}}$ structure--stiffness pairs $(\mathcal T_i,\mathbf c_i)$, where $\mathbf c_i=\mathbf c(\mathcal T_i)$~\citep{lin2026trussgpt}:
\begin{equation}
\mathcal L_{\mathrm{NLL}}(\theta)=-\sum_{i=1}^{N_{\mathrm{SFT}}}\sum_{t=1}^{L_i}\log p_\theta(s_{i,t}\mid\mathbf s_{i,<t},\mathbf c_i).
\label{eq:sft-loss}
\end{equation}
Here $\mathbf s_i=(s_{i,1},\ldots,s_{i,L_i})$ is the scored EOTR sequence after the supplied $\langle\mathrm{SOS}\rangle$; $L_i$ includes $\langle\mathrm{EOS}\rangle$ and excludes padding and continuous prefixes. Supplementary Material Section~\ref{app:settings} gives the training schedules and implementation settings.

SMCO continues from the SFT model. Let $\mathcal D_{\mathrm{target}}$ denote the training-target distribution, and define the Group Sequence Policy Optimization (GSPO) length-normalized sequence ratio~\citep{zheng2025gspo} by $\eta_i(\theta)=\exp\{L_i^{-1}[\log p_\theta(\mathbf s_i\mid\mathbf c^\star)-\log p_{\theta_{\mathrm{old}}}(\mathbf s_i\mid\mathbf c^\star)]\}$. With clip widths $\epsilon_{\mathrm l},\epsilon_{\mathrm h}\ge0$, the policy objective is
\begin{equation}
\begin{aligned}
&\mathcal J_{\mathrm{SMCO}}(\theta)
=\mathbb E_{\substack{\mathbf c^\star\sim\mathcal D_{\mathrm{target}}\\\mathcal S\sim p_{\theta_{\mathrm{old}}}^{k}}}\Biggl[\frac1k\sum_{i=1}^{k}\min\Bigl\{\eta_i(\theta)\widehat A_i^{\mathrm{set}},\\
&\quad\operatorname{clip}(\eta_i(\theta),1-\epsilon_{\mathrm l},1+\epsilon_{\mathrm h})\widehat A_i^{\mathrm{set}}\Bigr\}\Biggr].
\end{aligned}
\label{eq:smco}
\end{equation}
Here $\operatorname{clip}(z,a,b)$ truncates $z$ to $[a,b]$, and $p_{\theta_{\mathrm{old}}}^{k}$ denotes $k$ independent samples for the same target. We maximize this objective with rewards, computed advantages, and old-policy probabilities fixed during each update. Candidate interactions enter through the advantages; each sequence has one ratio and one clipping decision. Group normalization, length normalization, and clipping define the practical surrogate, whose relationship to the raw on-policy reward gradient is derived in Supplementary Material Section~\ref{app:smco}.

\section{Experiments}
\label{sec:experiments}

\subsection{Experimental setup}
\label{sec:setup}

\textbf{Implementation details.} We evaluate all methods with ae108 using circular Timoshenko beams at $E=1$, $\nu=0.3$, and relative density $\rho=0.15$~\citep{zheng2023unifying,mechanics2020ae108}. TrussOrbit uses structure pretraining, stiffness-conditioned SFT, and SMCO with 32 candidates per training target. Supplementary Material Sections~\ref{app:solver} and~\ref{app:settings} detail the solver, training schedules, and implementation settings.

\textbf{Metrics.} Adapting MetamatBench~\citep{chen2025metamatbench} to stiffness-conditioned inverse design, we report Representation Support ratio---the percentage of canonical corpus structures admitted by a method's representation and adapter---and four metric categories (detailed definitions appear in Supplementary Material Section~\ref{app:metrics}).

\textit{Accuracy:} Across targets with a selected FEM-successful response, we normalize independent stiffness-component errors by frozen training-split maximum-to-minimum ranges and report normalized mean absolute error (NMAE), normalized root mean square error (NRMSE), and the coefficient of determination ($R^2$).

\textit{Diversity:} Comparing FEM-valid generated unit-cell node geometries against reference test geometries under pairwise node-matching distance and a fixed threshold, coverage recall and precision report the percentages of reference test geometries and FEM-valid generated geometries, respectively, matching at least one counterpart.

\textit{Validity:} A candidate is valid if and only if it parses, completes FEM evaluation, and satisfies all four structural checks: dangling restriction, connectivity, unit-cell symmetry, and lattice periodicity. Single-candidate validity reports the percentage of valid requested candidate slots, whereas best-of-$k$ validity reports the percentage of requested targets with at least one valid candidate.

\textit{Effectiveness:} Mean evaluation time (MET; reported as Time) averages target-to-output wall-clock time across requested targets. Single-candidate time excludes model loading and FEM evaluation, whereas best-of-$k$ times include candidate generation and FEM solution across the $k$-candidate budget.

\textbf{Baselines.} UniTruss, GraphMetaMat, TrussGPT, and MACE (an energy-conserving equivariant graph neural network surrogate for lattice elasticity) cover latent optimization, graph generation, structural-language generation, and equivariant surrogate-guided design~\citep{zheng2023unifying,maurizi2025graphmetamat,lin2026trussgpt,grega2024energy}. We retain their native generation protocols and evaluate outputs with the common FEM pipeline; Table~\ref{tab:inverse-design} reports their Representation Support ratio. A separate policy comparison uses SFT, REINFORCE leave-one-out (RLOO), Group Relative Policy Optimization (GRPO), GSPO, SetPO, and SMCO~\citep{ahmadian2024back,shao2024deepseekmath,zheng2025gspo,li2026setpo}. The baseline objectives and implementation settings appear in Supplementary Material Sections~\ref{app:smco} and~\ref{app:settings}.

\subsection{Comparison}
\label{sec:comparison}

\subsubsection{Quantitative analysis}
\label{sec:quantitative-comparison}

Table~\ref{tab:inverse-design} evaluates direct single-candidate generation and multi-candidate test-time scaling (Supplementary Material Section~\ref{app:best-of-k-ablation}). Stiffness errors use FEM-successful outputs, and multi-candidate selection returns the valid candidate with the lowest NRMSE per target.

\begin{table*}[t]
  \centering
  \caption{Inverse-design comparison under the unified FEM protocol. Single-candidate time excludes FEM evaluation, whereas all best-of-$k$ times include FEM solution time. Bold marks the best value per metric column (including displayed-precision ties).}
  \label{tab:inverse-design}
  \footnotesize
  \setlength{\tabcolsep}{2pt}
  \begin{tabular*}{\linewidth}{@{\extracolsep{\fill}}lrrrrrrrr@{}}
    \toprule
    Method & \shortstack{Validity\\(\%) $\uparrow$} & NMAE $\downarrow$ & NRMSE $\downarrow$ & \shortstack{Coverage\\Precision (\%) $\uparrow$} & \shortstack{Coverage\\Recall (\%) $\uparrow$} & \shortstack{Time\\(ms/target) $\downarrow$} & $R^2$ $\uparrow$ & \shortstack{Representation\\Support ratio (\%)} \\
    \midrule
    UniTruss~\citep{zheng2023unifying} & 37.70 & 0.0597 & 0.0749 & 87.64 & 73.30 & 13,376.47 & 0.3241 & 64.33 \\
    GraphMetaMat~\citep{maurizi2025graphmetamat} & 75.50 & 0.0889 & 0.1090 & 79.91 & 65.30 & 8,668.08 & -0.6866 & 9.16 \\
    TrussGPT~\citep{lin2026trussgpt} & 1.18 & 0.0609 & 0.0776 & \textbf{100.00} & 1.20 & 136.48 & 0.0683 & 35.68 \\
    MACE~\citep{grega2024energy} & \textbf{100.00} & 0.0142 & 0.0179 & 99.25 & \textbf{100.00} & 26,749.97 & 0.9591 & \textbf{100.00} \\
    \midrule
    TrussOrbit & 93.27 & 0.0354 & 0.0432 & 99.07 & 99.80 & \textbf{20.70} & 0.6992 & \textbf{100.00} \\
    TrussOrbit (best-of-16) & \textbf{100.00} & 0.0133 & 0.0187 & 99.26 & \textbf{100.00} & 796.71 & 0.9470 & \textbf{100.00} \\
    TrussOrbit (best-of-256) & \textbf{100.00} & \textbf{0.0119} & \textbf{0.0132} & 99.35 & \textbf{100.00} & 16,592.81 & \textbf{0.9794} & \textbf{100.00} \\
    \bottomrule
  \end{tabular*}
\end{table*}

In direct generation, TrussOrbit surpasses UniTruss, GraphMetaMat, and TrussGPT in stiffness accuracy, validity, and coverage recall at much lower latency. Those baselines instead expose sharp trade-offs: UniTruss and TrussGPT obtain lower error on valid outputs than GraphMetaMat under severe validity losses, leaving TrussGPT's top coverage precision with negligible recall, whereas GraphMetaMat combines higher validity with large error and negative $R^2$.

Under multi-candidate scaling (including FEM solves), TrussOrbit ties surrogate-guided MACE at full validity and coverage recall at the smaller budget with lower NMAE and shorter reported runtime, whereas MACE retains lower NRMSE and higher $R^2$. At the larger budget, TrussOrbit surpasses MACE across all stiffness-accuracy metrics and coverage precision at lower reported runtime while tying at full validity and recall.

Only TrussOrbit and MACE achieve 100\% Representation Support and jointly maintain high validity, coverage precision, and recall, whereas the remaining baselines omit substantial Pmmm regions.

\subsubsection{Out-of-distribution evaluation}
\label{sec:ood}

Table~\ref{tab:ood} compares GraphMetaMat and single-candidate TrussOrbit on all 69,262 test targets (including OOD subsets) and near/far out-of-distribution (Near-/Far-OOD) splits stratified by max--min normalized distance to the nearest training stiffness (Supplementary Material Section~\ref{app:ood-targets}).

\begin{table}[t]
  \centering
  \caption{Out-of-distribution inverse design. Bold indicates the best value within each target group; all ties at the displayed precision are highlighted.}
  \label{tab:ood}
  \small
  \setlength{\tabcolsep}{3pt}
  \begin{tabular*}{\linewidth}{@{\extracolsep{\fill}}lrrrr@{}}
    \toprule
    Method & \shortstack{Validity\\(\%) $\uparrow$} & NMAE $\downarrow$ & NRMSE $\downarrow$ & $R^2$ $\uparrow$ \\
    \midrule
    \multicolumn{5}{l}{\textbf{(a) Control group}} \\
    GraphMetaMat & 75.50 & 0.0889 & 0.1090 & -0.6866 \\
    TrussOrbit & \textbf{93.27} & \textbf{0.0354} & \textbf{0.0432} & \textbf{0.6992} \\
    \midrule
    \multicolumn{5}{l}{\textbf{(b) Near-OOD: $N_{\mathrm{Near}}=1{,}000$}} \\
    GraphMetaMat & 72.20 & 0.1085 & 0.1356 & -0.7443 \\
    TrussOrbit & \textbf{91.60} & \textbf{0.0555} & \textbf{0.0704} & \textbf{0.5250} \\
    \midrule
    \multicolumn{5}{l}{\textbf{(c) Far-OOD: $N_{\mathrm{Far}}=518$}} \\
    GraphMetaMat & 62.74 & 0.1262 & 0.1589 & -0.6178 \\
    TrussOrbit & \textbf{91.12} & \textbf{0.0711} & \textbf{0.0899} & \textbf{0.4687} \\
    \bottomrule
  \end{tabular*}
\end{table}

Across the control and OOD splits, single-candidate TrussOrbit surpasses GraphMetaMat on every validity and stiffness-accuracy metric. Although error grows progressively from the control group to Near-OOD and Far-OOD, TrussOrbit preserves high structural validity with minimal drop and retains positive $R^2$ through Far-OOD, whereas GraphMetaMat suffers sharper validity loss and yields negative $R^2$ throughout.

\subsubsection{Qualitative analysis}
\label{sec:qualitative-comparison}

\begin{figure*}[t]
  \centering
  \includegraphics[width=\linewidth]{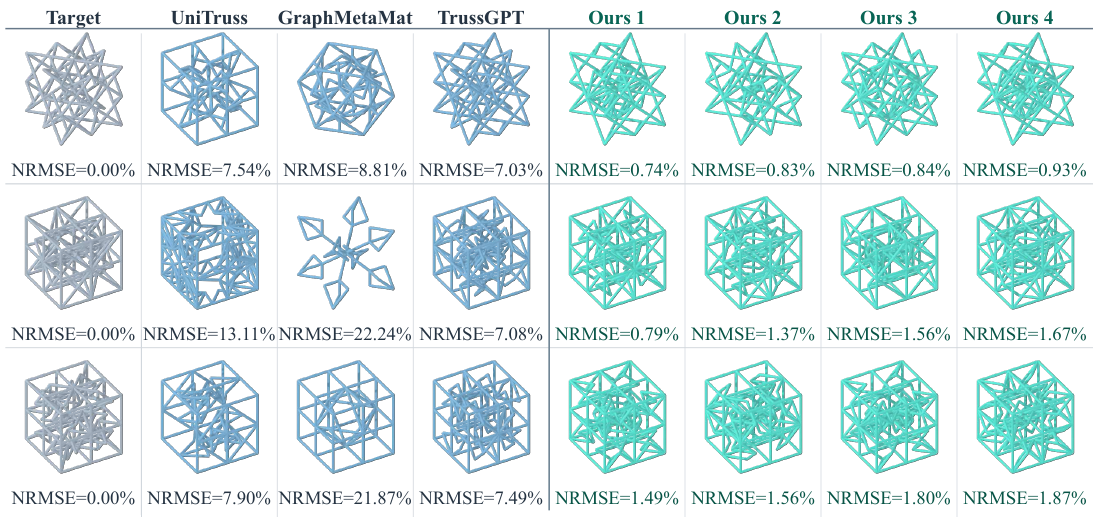}
  \caption{Qualitative comparison across target stiffnesses: Target shows the reference structure defining $\mathbf c^\star$, Ours 1--4 show TrussOrbit candidates, and labels report NRMSE.}
  \label{fig:qualitative-comparison}
\end{figure*}

Figure~\ref{fig:qualitative-comparison} contrasts selected low-error TrussOrbit candidates against higher-error UniTruss, GraphMetaMat, and TrussGPT outputs across representative target stiffnesses. For each reference target, Ours 1--4 maintain consistently lower NRMSE than every shown baseline while realizing distinct strut connectivities alongside the reference structure, illustrating diverse valid structural solutions for the same $\mathbf c^\star$ consistent with Table~\ref{tab:inverse-design}.

\Needspace{16\baselineskip}
\subsection{Ablation study}
\label{sec:ablation}

\paragraph{Representation ablation.}
In Table~\ref{tab:ablations} (top), under a shared backbone, training split, decoding setup, and Pmmm symmetry expansion, EOTR substantially shortens sequences, accelerates decoding, and reduces invalid generation relative to node-pair and node-index-pair encodings, jointly improving speed and structural validity. This ablation evaluates pretrained base models before SFT and SMCO, rather than the complete TrussOrbit model, to isolate representation effectiveness.

\begin{table}[t]
\centering
\caption{Representation (top) and policy-objective (bottom) ablations; Length is mean test encoding length over 69,262 structures.}
\label{tab:ablations}
\footnotesize
\setlength{\tabcolsep}{4pt}
\textbf{(a) EOTR representation}\par\vspace{-2pt}
\begin{tabular*}{\linewidth}{@{\extracolsep{\fill}}lrrr@{}}
\toprule
Encoding & Length (tokens) $\downarrow$ & Time (ms) $\downarrow$ & Validity (\%) $\uparrow$ \\
\midrule
Node pair & 740.79 & 96.37 & 88.15 \\
Node index pair & 450.19 & 52.46 & 90.95 \\
EOTR & \textbf{75.07} & \textbf{23.28} & \textbf{95.39} \\
\bottomrule
\end{tabular*}\par\vspace{3pt}
\textbf{(b) Policy objective}\par\vspace{-2pt}
\begin{tabular*}{\linewidth}{@{\extracolsep{\fill}}lrrr@{}}
\toprule
Method & Validity (\%) $\uparrow$ & NMAE $\downarrow$ & NRMSE $\downarrow$ \\
\midrule
SFT & 92.64 & 0.0371 & 0.0479 \\
SFT+RLOO & 92.39 & 0.0410 & 0.0526 \\
SFT+GRPO & 92.46 & 0.0409 & 0.0569 \\
SFT+GSPO & 92.72 & 0.0361 & 0.0544 \\
SFT+SetPO & 92.87 & 0.0387 & 0.0522 \\
SFT+SMCO (Ours) & \textbf{93.27} & \textbf{0.0354} & \textbf{0.0432} \\
\bottomrule
\end{tabular*}
\end{table}

\paragraph{Policy-objective ablation.}
From the shared SFT checkpoint, Table~\ref{tab:ablations} (bottom) compares SMCO against group- and set-level policy-optimization baselines~\citep{ahmadian2024back,shao2024deepseekmath,zheng2025gspo,li2026setpo} under identical targets, decoding, and physical checks (Supplementary Material Section~\ref{app:settings}). GSPO slightly improves validity and NMAE whereas SetPO improves only validity and degrades NMAE; both worsen single-candidate NRMSE, while SMCO jointly improves all three metrics. Against a direct-reward control sharing the rewards and GSPO update, null-slot marginal credit improves single-candidate validity, stiffness accuracy, and distinct matched topologies per target (Supplementary Material Section~\ref{app:smco-direct-control}). Under multi-candidate evaluation, SMCO lowers stiffness error across all tested budgets, ties SFT at full target success at larger budgets, and expands distinct matched topologies per target (Supplementary Material Sections~\ref{app:multi-solution} and~\ref{app:best-of-k-ablation}).

\begin{figure}[t]
\centering
\includegraphics[width=\linewidth]{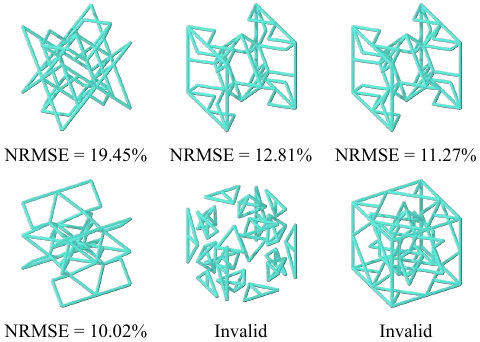}
\caption{TrussOrbit failures: four valid high-NRMSE candidates and two structurally Invalid outputs.}
\label{fig:failure-cases}
\end{figure}

\section{Conclusion}
\label{sec:conclusion}

TrussOrbit pairs EOTR with SMCO for stiffness-conditioned inverse design of periodic trusses on a unified canonical corpus relabeled under a common FEM protocol. Encoding representative node coordinates and edge orbits covers the entire Pmmm corpus without fixed node templates. Compared with direct strut encodings, this compact representation shortens sequences, speeds up autoregressive decoding, and lowers invalid generation. Starting from supervised fine-tuning, SMCO assigns fixed-cardinality marginal credit from stiffness-matching and binary validity feedback across candidate groups. It improves validity and stiffness accuracy across all tested edge encodings while remaining strongest with EOTR. On EOTR, SMCO also outperforms alternative policy objectives and yields more topologically distinct matched structures per target at a fixed budget. Together, single-pass TrussOrbit avoids the validity, accuracy, and geometry-coverage compromises of prior generative models at lower latency. Sampling multiple candidates further lowers stiffness error on canonical structures unseen in training (Supplementary Material Section~\ref{app:train-overlap}) and surpasses surrogate-guided optimization in stiffness accuracy and runtime at larger budgets.

However, TrussOrbit still produces occasional high-error or structurally invalid candidates (Figure~\ref{fig:failure-cases}). All training labels and evaluations rely solely on the ae108 FEM solver with circular Timoshenko beams and condition generation on nine independent linear-elastic stiffness components of Pmmm unit cells at fixed material properties and relative density. Behavior under other finite-element solvers, richer mechanical specifications such as full stress--strain curves, other symmetry groups, and variable constituent materials or relative densities remains unverified. Future work will test cross-solver consistency, extend conditioning to nonlinear responses and broader symmetry, material, and density settings, and reduce failures on difficult stiffness targets.

\section*{LLM Usage Statement}
OpenAI Codex assisted with organizing the manuscript, editing language, checking correspondence between the description and the implementation, and preparing LaTeX sources. The authors are responsible for validating the method, experiments, citations, and final claims.

\bibliography{references}
\bibliographystyle{ieeenat_fullname}

\clearpage
\raggedbottom
\section*{Supplementary Material}
TrussOrbit (Ours) uses \textbf{Edge Orbit Truss Representation (EOTR)} and completes three training stages: structure pretraining, supervised fine-tuning (SFT), and \textbf{Setwise Marginal Credit Optimization (SMCO)}. Tables label this model SFT+SMCO; SFT denotes the checkpoint before SMCO.

\appendix

\section{EOTR representation and dataset construction}
\label{app:data}

\subsection{Canonical representation and source integration}

We construct the TrussOrbit dataset by converting Pmmm-compatible structures from UniTruss, GraphMetaMat, TrussGPT, and PiezoTruss into the common \textbf{Edge Orbit Truss Representation (EOTR)}~\citep{zheng2023unifying,maurizi2025graphmetamat,lin2026trussgpt,sharma2025piezoelectric}. TrussGPT supplies separate property and stress--strain collections, yielding five input collections from four published sources. Table~\ref{tab:source-records} accounts for each input collection: validity filtering precedes the within-source counts of unique and duplicate records.

\begin{table*}[t]
\centering
\caption{Source collections before global deduplication.}
\label{tab:source-records}
\small
\setlength{\tabcolsep}{2pt}
\begin{tabular*}{\linewidth}{@{\extracolsep{\fill}}lrrrrr@{}}
\toprule
Source & Observed & Valid & Invalid & Unique & Duplicates \\
\midrule
UniTruss & 960,244 & 960,244 & 0 & 960,195 & 49 \\
GraphMetaMat & 900,000 & 897,006 & 2,994 & 894,808 & 2,198 \\
TrussGPT property & 248,780 & 243,657 & 5,123 & 243,447 & 210 \\
TrussGPT response & 298,941 & 298,941 & 0 & 298,603 & 338 \\
PiezoTruss DS2 & 965,685 & 962,471 & 3,214 & 960,195 & 2,276 \\
\bottomrule
\end{tabular*}
\end{table*}

\begin{figure*}[t]
\centering
\includegraphics[width=\linewidth]{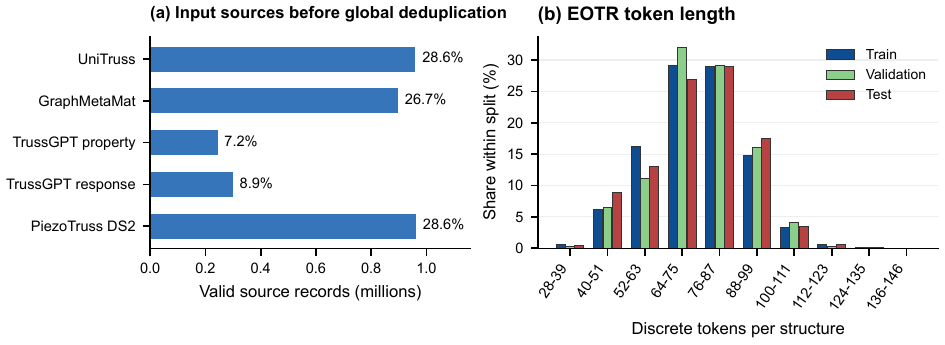}
\caption{Source records and EOTR lengths. (a) Shares refer to valid source records before global deduplication; overlapping collections are counted at their inputs. (b) Each histogram is normalized by its own split size.}
\label{fig:supp-sources-lengths}
\end{figure*}

We then deduplicate identical EOTR sequences across all sources. This reduces 3,362,319 valid input records to 1,492,505 canonical structures, a 55.61\% reduction. Four-round Weisfeiler--Lehman (WL4) refinement~\citep{shervashidze2011weisfeiler} defines the topology signature used to group the structures into 452,791 families. We assign each family to one split, so training, validation, and test are disjoint under this signature. Table~\ref{tab:split-profile} and Figure~\ref{fig:supp-sources-lengths} report the source record shares, split sizes, and EOTR sequence-length distributions.

\begin{table*}[t]
\centering
\caption{Dataset splits and EOTR sequence lengths. P95 denotes the 95th percentile.}
\label{tab:split-profile}
\small
\setlength{\tabcolsep}{2pt}
\begin{tabular*}{\linewidth}{@{\extracolsep{\fill}}lrrrrr@{}}
\toprule
Split & Structures & Mean length & Median & P95 & Max \\
\midrule
Train & 1,336,666 & 74.433 & 75 & 98 & 146 \\
Validation & 86,577 & 75.372 & 75 & 97 & 130 \\
Test & 69,262 & 75.075 & 76 & 99 & 137 \\
All & 1,492,505 & 74.517 & 75 & 98 & 146 \\
\bottomrule
\end{tabular*}
\end{table*}

EOTR stores each node-orbit representative $\bar v_i$ as three coordinate tokens in $(x,y,z)$ order. The token $\mathrm{COORD}_j$ has grid index $j\in\{0,\ldots,1024\}$, numeric token ID $4+j$, and decoded coordinate value $j/1024$. All axes share these 1,025 tokens; position within the tuple identifies the axis. The midpoint $j=512$ represents $1/2$ exactly and remains fixed under reflection across the coordinate midplane.

Edge-orbit record $(U_{i_m},\mathrm{VGH}_{j_m,h_m})$ specifies the strut from $\bar v_{i_m}$ to $g_{h_m}(\bar v_{j_m})$. Here $i_m$ and $j_m$ index the source and target node-orbit representatives, and $h_m$ selects the relative symmetry operation. $U_{i_m}$ is one source-index token, while $\mathrm{VGH}_{j_m,h_m}$ combines the target index and operation in one token, so each edge orbit uses two tokens. Applying the eight Pmmm operations recovers the full edge orbit.

The operations $g_0,\ldots,g_7$ follow the order $I,R_x,R_y,R_{xy},R_z,R_{xz},R_{yz},R_{xyz}$. Here $I$ is the identity, $R_x$, $R_y$, and $R_z$ reflect across the corresponding coordinate midplanes, and combined subscripts denote compositions. Canonically ordered node and edge orbits give the stored length
\begin{equation}
L_{\mathrm{EOTR}}(\mathcal T)=3N_v+2N_e+3.
\label{eq:supp-token-length}
\end{equation}
Here $N_v$ and $N_e$ count node and edge orbits. The three additional tokens are start of sequence (SOS), EDGES, and end of sequence (EOS). Table~\ref{tab:eotr-vocabulary} specifies the 2,469-token vocabulary: four special tokens, including padding (PAD), 1,025 coordinate tokens, 160 source-index tokens, and $160\times8$ joint target-operation tokens. Stored lengths exclude the continuous stiffness prefix; the codec accepts up to 1,024 discrete tokens, and the observed dataset maximum is 146. In training objectives, the scored length excludes the externally supplied SOS, as defined in Section~\ref{app:sequence-probabilities}.

Algorithm~\ref{alg:eotr-canonicalization} specifies the canonical ordering used by the codec. Input coordinates are finite and lie in the source unit domain; an octant input is expanded into the full cell before quantization. Coincident symmetry copies are merged by exact coordinate equality (zero tolerance, with signed zeros identified). Distinct full-cell nodes that collide after quantization are rejected. All sorting and minima below are lexicographic, and $\operatorname{rint}$ rounds to the nearest integer with ties to even. On integer coordinates, a reflection maps $q_d$ to $M-q_d$. Operation identifiers (IDs) use the order defined above, so composition is bitwise exclusive OR (XOR, $\oplus$).

\begin{algorithm*}[t]
\caption{EOTR canonicalization}
\label{alg:eotr-canonicalization}
\small
\begin{algorithmic}
\Require Coordinates $X$, undirected edges $\mathcal E$, source mode; $M=1024$.
\If{octant input}
    \State Expand $(X,\mathcal E)$ using $x\mapsto(s\odot x+\mathbf1)/2$, $s\in\{-1,1\}^3$.
    \State Merge exactly coincident expanded nodes and remap edge endpoints.
\EndIf
\State Replace $\mathcal E$ by its set of unordered endpoint pairs; reject self-loops.
\State Quantize each full-cell coordinate: $q_v\leftarrow\operatorname{rint}(M x_v)$.
\State Reject duplicate quantized coordinates; require node and edge closure under all $g_h$.
\State For each point $q$, set $r(q)_d\leftarrow\min(q_d,M-q_d)$ for $d\in\{x,y,z\}$.
\State $R\leftarrow\operatorname{sort}(\operatorname{unique}\{r(q)\})$; index representatives from $1$.
\State For each point $q$, let $i(q)$ be the index satisfying $R_{i(q)}=r(q)$.
\State $A(q)\leftarrow\{h\in\{0,\ldots,7\}:g_h(R_{i(q)})=q\}$; retain every matching operation.
\State Initialize the edge-key set $K\leftarrow\varnothing$.
\ForAll{edges $\{u,v\}\in\mathcal E$, with $(p,q)=(q_u,q_v)$}
    \State $C\leftarrow\{(i(p),i(q),a\oplus b):a\in A(p),\ b\in A(q)\}$.
    \State $C\leftarrow C\cup\{(j,i,h):(i,j,h)\in C\}$; $K\leftarrow K\cup\{\min C\}$.
\EndFor
\State $K\leftarrow\operatorname{sort}(K)$; each distinct edge-orbit key now occurs once.
\State Require expanded orbits to reconstruct the graph and pass codec size and topology checks.
\State $t\leftarrow[\mathrm{SOS}]\,\Vert\,[\mathrm{COORD}_{R_{i,x}},\mathrm{COORD}_{R_{i,y}},\mathrm{COORD}_{R_{i,z}}]_{i=1}^{|R|} $
\Statex $\,\Vert\,[\mathrm{EDGES}]$.
\State For $(i,j,h)$ in $K$ order, append $[U_i,\mathrm{VGH}_{j,h}]$ to $t$.
\State Append $\mathrm{EOS}$; reject sequences exceeding the length limit; \Return $t$.
\end{algorithmic}
\end{algorithm*}

\begin{figure*}[t]
\centering
\includegraphics[width=\linewidth]{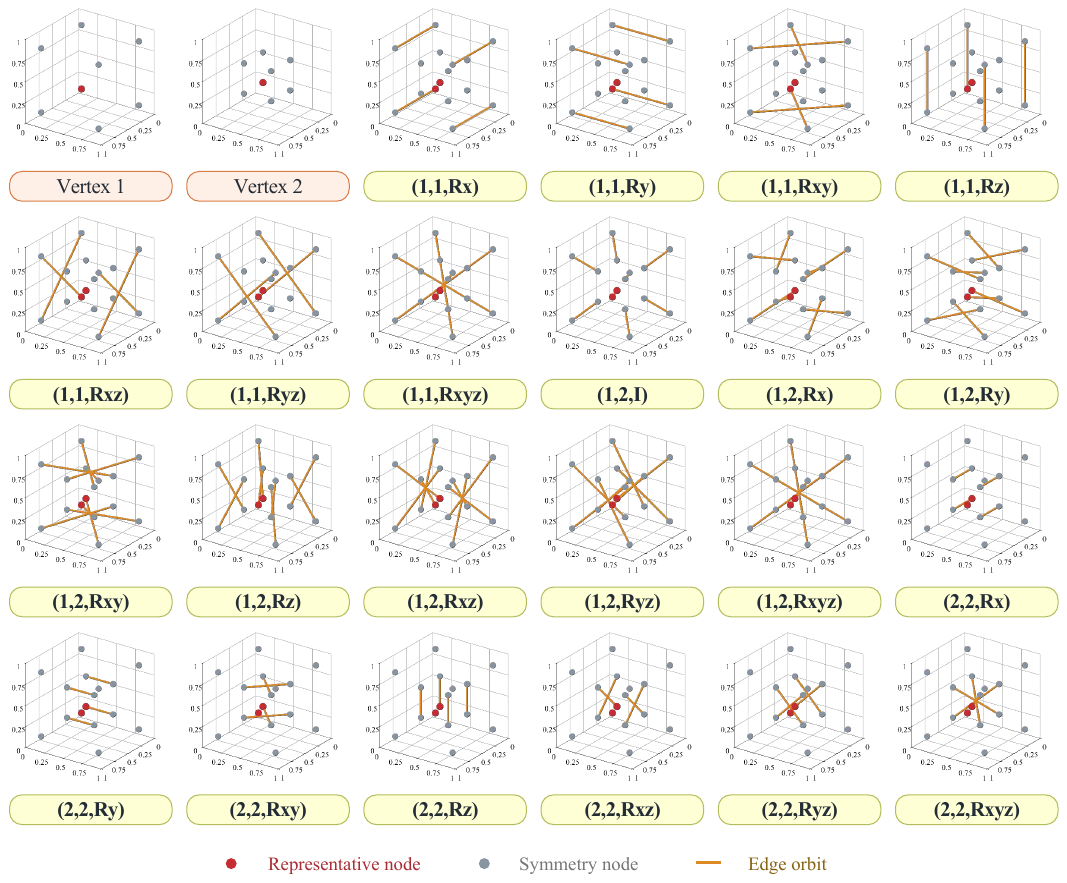}
\caption{Node and edge orbits under Pmmm symmetry. Red and gray points denote representative and symmetry-related nodes. Orange segments show the edge orbit encoded by $U_i$ and $\mathrm{VGH}_{j,h}$, where $h$ selects the relative symmetry operation.}
\label{fig:supp-edge-orbits}
\end{figure*}

Figure~\ref{fig:supp-edge-orbits} illustrates the node orbits and edge-orbit records for two representative nodes. A node on a reflection plane can have several operation IDs in $A(q)$; enumerating all of them and both endpoint orders before taking the minimum gives one edge key. Small codec checks cover generic nodes, reflection-plane nodes, plane intersections, and the cell center: 40 random node relabelings, edge permutations, and endpoint reversals per test graph preserve its sequence, and decoding followed by re-encoding reproduces the same sequence.

\begin{table*}[t]
\centering
\caption{EOTR token vocabulary.}
\label{tab:eotr-vocabulary}
\small
\setlength{\tabcolsep}{2pt}
\renewcommand{\arraystretch}{1.12}
\begin{tabularx}{\linewidth}{@{}llrr>{\raggedright\arraybackslash}X@{}}
\toprule
Sequence part & Token & Token IDs & Count & Description \\
\midrule
Special & \texttt{PAD} & 0 & 1 & Padding \\
 & \texttt{SOS} & 1 & 1 & Sequence start \\
 & \texttt{EDGES} & 2 & 1 & Node/edge delimiter \\
 & \texttt{EOS} & 3 & 1 & Sequence end \\
\midrule
Node geometry & $\mathrm{COORD}_j$ & 4--1028 & 1,025 & Grid index $j=0,\ldots,1024$; ID $4+j$; value $j/1024$. Shared by $x$, $y$, and $z$. \\
\midrule
Edge orbits & $U_i$ & 1029--1188 & 160 & Source node-orbit index $i=1,\ldots,160$ \\
 & $\mathrm{VGH}_{j,h}$ & 1189--2468 & 1,280 & Target node-orbit index $j=1,\ldots,160$ and operation $h=0,\ldots,7$; ID $1189+8(j-1)+h$ \\
\bottomrule
\end{tabularx}
\end{table*}

\subsection{Topology complexity and stiffness coverage}

\begin{figure*}[t]
\centering
\includegraphics[width=\linewidth]{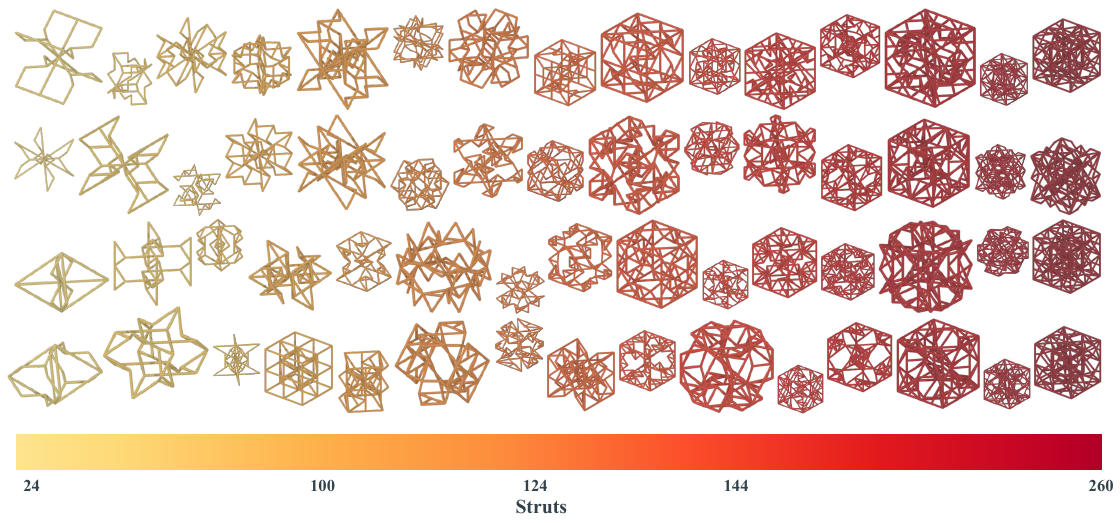}
\caption{Examples from the TrussOrbit dataset, colored by full-cell strut count (24--260), illustrating sparse and dense connectivity patterns.}
\label{fig:dataset-examples}
\end{figure*}

Figure~\ref{fig:dataset-examples} illustrates the range of connectivity patterns in the dataset.

\begin{figure*}[t]
\centering
\includegraphics[width=\linewidth]{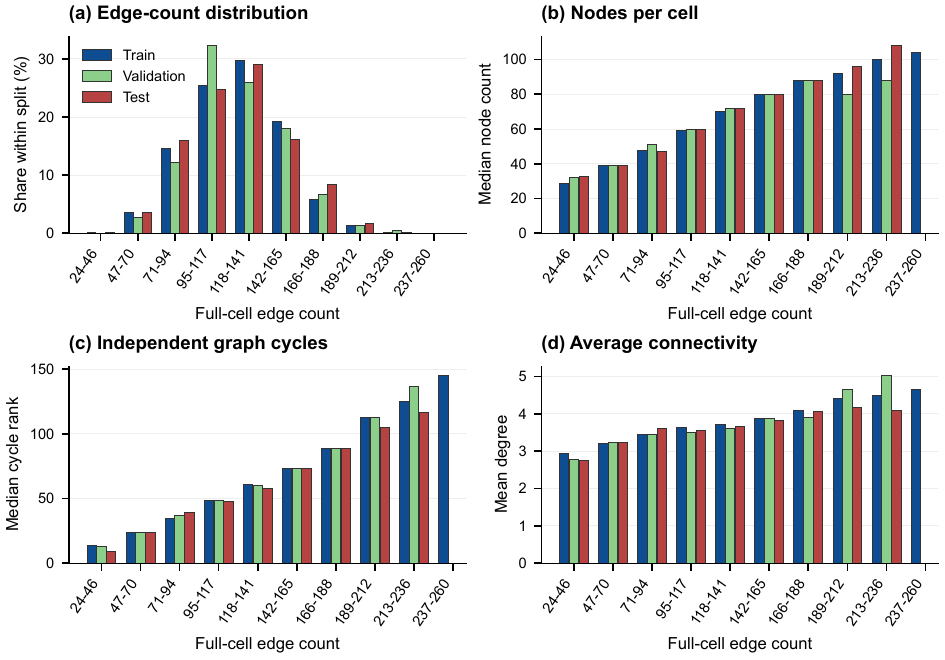}
\caption{Topology complexity by full-cell edge count. (a) Within-split frequency. (b) Median node count. (c) Median cycle rank. (d) Mean of the per-structure mean degree. All four panels use the same edge-count bins and split colors.}
\label{fig:supp-topology}
\end{figure*}

We characterize each connected full-cell graph by its node count $|V|$, edge count $|\mathcal E|$, cycle rank $|\mathcal E|-|V|+1$, and mean degree $\frac{2|\mathcal E|}{|V|}$. Ten non-overlapping integer edge-count ranges span 24--260 struts. Figure~\ref{fig:supp-topology} compares their frequency and conditional topology statistics across splits. A missing bar in a topology-statistic panel denotes an empty split/bin combination.

\begin{figure*}[t]
\centering
\begin{minipage}[b]{0.48\linewidth}
\centering
\includegraphics[width=\linewidth,height=5cm,keepaspectratio]{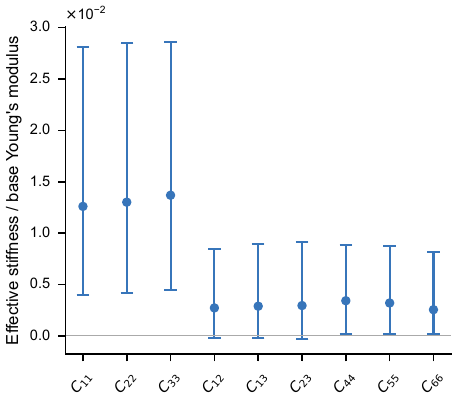}
\par\smallskip
{\small (a) Stiffness distribution\par}
\end{minipage}\hfill
\begin{minipage}[b]{0.48\linewidth}
\centering
\includegraphics[width=\linewidth,height=5cm,keepaspectratio]{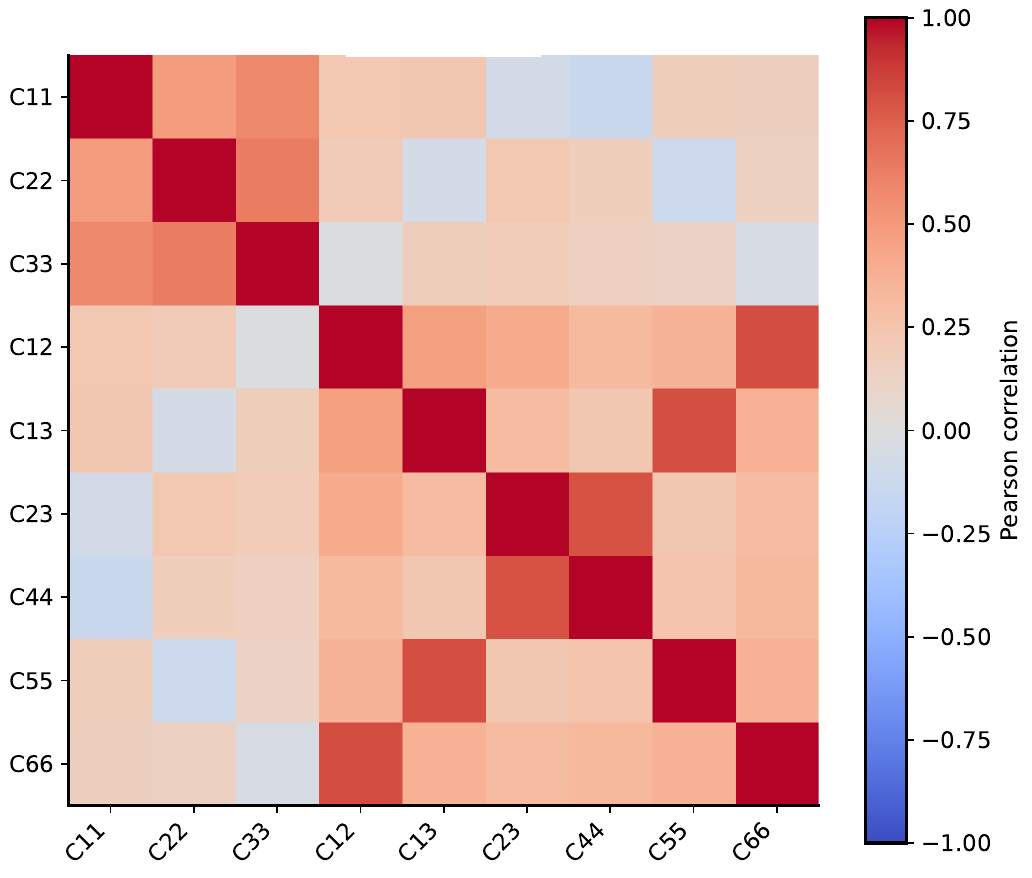}
\par\smallskip
{\small (b) Component correlations\par}
\end{minipage}
\caption{Stiffness coverage. (a) Median and 5th--95th percentile intervals across the full corpus. (b) Correlations between stiffness components.}
\label{fig:supp-c9}
\end{figure*}

All 1,492,505 canonical records have labels from the common ae108 finite-element method (FEM) pipeline~\citep{mechanics2020ae108} in Section~\ref{app:solver}. We use the main-paper component order $(C_{11},C_{22},C_{33},C_{12},C_{13},C_{23},C_{44},C_{55},C_{66})$. Figure~\ref{fig:supp-c9} summarizes the full-corpus stiffness distributions and correlations. Conditioning means and standard deviations, min--max ranges for evaluation, and 5th--95th percentile widths for reinforcement-learning rewards are computed from the training split and frozen before use.

\subsection{Dataset scale and topology diversity}

Table~\ref{tab:topology-comparison} separates dataset size from topology coverage in published three-dimensional truss collections. \citet{bastek2022inverting} generate geometric variants of source-defined topologies, while UniTruss combines node and edge perturbations with superposition~\citep{zheng2023unifying}. The TrussOrbit dataset counts canonical structures after exact-EOTR deduplication and groups them by the WL4 signature used for splitting.

\begin{table}[t]
\centering
\caption{Scale and topology coverage of physics-labeled three-dimensional (3D) truss datasets. Published topology counts follow each source's definition; TrussOrbit counts WL4 families after exact-EOTR deduplication.}
\label{tab:topology-comparison}
\small
\setlength{\tabcolsep}{2pt}
\begin{tabularx}{\linewidth}{@{}p{0.31\linewidth}rr>{\raggedright\arraybackslash}X@{}}
\toprule
Dataset & Records & \shortstack{Topology\\count} & Stiffness labels \\
\midrule
\citet{bastek2022inverting} & 3,000,000 & 262 & 21 components \\
UniTruss~\citep{zheng2023unifying} & 965,736 & 2,848 & 9 components \\
TrussOrbit dataset & 1,492,505 & 452,791 & 9 components \\
\bottomrule
\end{tabularx}
\end{table}

Geometric variants contribute separate records, whereas topology counts group structures by connectivity. The source-specific topology definitions and our WL4 grouping differ, so the counts describe each collection under its stated convention. A direct topology ranking requires a shared graph construction and equivalence criterion.

\FloatBarrier

\section{Complete derivation of SMCO}
\label{app:smco}

\textbf{Setwise Marginal Credit Optimization (SMCO)} assigns physical reward credit through fixed-cardinality null-slot comparisons. This section defines the sequence probabilities and baseline objectives, derives the raw marginal-credit identity, and specifies the normalized Group Sequence Policy Optimization (GSPO) training surrogate~\citep{zheng2025gspo}.

\subsection{Notation and sequence probabilities}
\label{app:sequence-probabilities}

For target stiffness $\mathbf c^\star\in\mathbb R^9$, let $\mathbf s_i=(s_{i,1},\ldots,s_{i,L_i})$ be the scored EOTR output following a supplied SOS. When decoding succeeds, the sequence specifies truss $\mathcal T_i$. Its probability is $p_\theta(\mathbf s_i\mid\mathbf c^\star)=\prod_{t=1}^{L_i}p_\theta(s_{i,t}\mid\mathbf c^\star,\mathbf s_{i,<t})$. The scored length $L_i$ includes EOS and excludes padding, continuous prefixes, and SOS; a complete stored sequence therefore has $L_i=L_{\mathrm{EOTR}}(\mathcal T_i)-1$. For one target, $\mathcal S=((\mathbf s_i,\mathcal T_i))_{i=1}^k$ denotes the rollout group, with an absent structure for a decoding failure. Each sampled sequence retains its slot, including repetitions and failures. The reward is invariant to slot order.

The policy-gradient identity below uses samples from $p_\theta$. The clipped objectives use samples from the frozen rollout policy $p_{\theta_{\mathrm{old}}}$. Rewards, old log probabilities, and advantages are held fixed during each policy-update phase. We define the token ratio and GSPO sequence ratio~\citep{shao2024deepseekmath,zheng2025gspo} by
\begin{align}
\rho_{i,t}(\theta)&=\frac{p_\theta(s_{i,t}\mid\mathbf c^\star,\mathbf s_{i,<t})}{p_{\theta_{\mathrm{old}}}(s_{i,t}\mid\mathbf c^\star,\mathbf s_{i,<t})},\label{eq:supp-token-ratio}\\
\eta_i(\theta)&=\left[\frac{p_\theta(\mathbf s_i\mid\mathbf c^\star)}{p_{\theta_{\mathrm{old}}}(\mathbf s_i\mid\mathbf c^\star)}\right]^{1/L_i}=\exp\!\left[\frac1{L_i}\sum_{t=1}^{L_i}\log\rho_{i,t}(\theta)\right].\label{eq:supp-sequence-ratio}
\end{align}
For scalar ratio $z$ and scalar advantage $A$, define the clipping operator
\begin{equation}
\mathcal C(z,A)=\min\!\left\{zA,\operatorname{clip}(z,1-\epsilon_{\mathrm l},1+\epsilon_{\mathrm h})A\right\}.
\label{eq:supp-clip}
\end{equation}
Setting $\epsilon_{\mathrm l}=\epsilon_{\mathrm h}$ recovers symmetric clipping. The nonnegative clip widths are method-specific hyperparameters; $\operatorname{clip}(z,a,b)$ truncates $z$ to the interval $[a,b]$.

For a vector $\mathbf z\in\mathbb R^k$, define $\mu(\mathbf z)=k^{-1}\sum_i z_i$, $\sigma(\mathbf z)=[k^{-1}\sum_i(z_i-\mu(\mathbf z))^2]^{1/2}$, and
\begin{equation}
\begin{gathered}
\mathcal N_i(\mathbf z)=\frac{z_i-\mu(\mathbf z)}{\sigma(\mathbf z)+\varepsilon_A},\\
 \varepsilon_A>0.
\end{gathered}
\end{equation}
A constant vector gives zero advantage.

\subsection{Baseline policy objectives in the same notation}
\label{app:rl-baselines}

Let $\mathcal D_{\mathrm{target}}$ denote the training-target distribution and $\beta\ge0$ the Kullback--Leibler (KL) regularization weight. Expectations in clipped objectives average over targets and groups sampled from the old policy. 

For a candidate that passes parsing, structural checks, and FEM evaluation, let $v_i^{\mathrm{val}}=1$ and $q_i=\exp(-\operatorname{NRMSE}^{\mathrm{RL}}_i/\tau_u)$, and set both rewards to zero for a failed candidate. Here NRMSE denotes normalized root mean square error and RL denotes reinforcement learning. Section~\ref{app:set-rewards} defines the error scale and $\tau_u$. The scalar task reward used by REINFORCE leave-one-out (RLOO), Group Relative Policy Optimization (GRPO), GSPO, and Set-Level Policy Optimization (SetPO) is $r_i=q_i+\lambda_{\mathrm{val}}v_i^{\mathrm{val}}$, with $\lambda_{\mathrm{val}}=0.5$, and $\mathbf r=(r_1,\ldots,r_k)$ collects the group rewards. 

When enabled, KL regularization uses a frozen reference policy $p_{\mathrm{ref}}$. These baselines share the task reward, validity checks, and test-time evaluation protocol. Their training group sizes, sampling settings, and optimizers are specified in Table~\ref{tab:rl-implementation-settings}.

\subsubsection{GRPO}

GRPO uses the group-relative outcome advantage $\bar A_i=\mathcal N_i(\mathbf r)$ for every scored token~\citep{shao2024deepseekmath}. We follow the group-relative estimator in the DeepSeekMath formulation and its official implementation references~\href{https://github.com/deepseek-ai/DeepSeek-Math}{DeepSeekMath} and~\href{https://github.com/verl-project/verl/blob/main/docs/algo/grpo.md}{veRL} (the HybridFlow reinforcement-learning framework~\citep{sheng2025hybridflow}). With $\ell_{i,t}=\log p_\theta(s_{i,t}\mid\mathbf c^\star,\mathbf s_{i,<t})-\log p_{\mathrm{ref}}(s_{i,t}\mid\mathbf c^\star,\mathbf s_{i,<t})$, define the sampled KL term
\begin{equation}
\kappa_{i,t}=e^{-\ell_{i,t}}+\ell_{i,t}-1.
\label{eq:supp-kl}
\end{equation}
For the official veRL GRPO recipe used here, $\beta=0.001$ is applied through the low-variance KL loss, and the token clip width is $0.2$; Table~\ref{tab:rl-implementation-settings} records the remaining method settings. The token-level clipped objective is
\begin{equation}
\mathcal J_{\mathrm{GRPO}}(\theta)=\mathbb E\!\left[\frac1k\sum_i\frac1{L_i}\sum_t\left\{\mathcal C(\rho_{i,t}(\theta),\bar A_i)-\beta\kappa_{i,t}\right\}\right].
\label{eq:supp-grpo}
\end{equation}
The KL penalty enters the objective separately from the group-normalized reward. Setting $\beta=0$ removes reference regularization. Implementation computes a ratio and clipping decision for every token before averaging within each sequence and then across the group.

\subsubsection{GSPO}

GSPO retains $\bar A_i=\mathcal N_i(\mathbf r)$ and replaces token ratios by Equation~\ref{eq:supp-sequence-ratio}~\citep{zheng2025gspo}. We use the sequence-level policy-loss formulation in the official~\href{https://github.com/verl-project/verl/tree/main/examples/gspo_trainer}{veRL GSPO implementation}, with lower and upper clip widths $3\times10^{-4}$ and $4\times10^{-4}$ and no KL loss; Table~\ref{tab:rl-implementation-settings} gives its rollout and optimizer settings:
\begin{equation}
\mathcal J_{\mathrm{GSPO}}(\theta)=\mathbb E\!\left[\frac1k\sum_i\mathcal C(\eta_i(\theta),\bar A_i)\right].
\label{eq:supp-gspo}
\end{equation}
The sequence log-probability difference is averaged over its scored tokens before exponentiation. Each sequence then contributes one clipped scalar term, with no additional length division outside $\eta_i$. A separately enabled reference penalty can be added to this policy term.

\subsubsection{RLOO}

The REINFORCE leave-one-out estimator treats a complete sequence as one action~\citep{ahmadian2024back}. Our implementation follows the sequence-reward and leave-one-out construction documented by the~\href{https://github.com/huggingface/trl/tree/main/trl/trainer}{official Transformer Reinforcement Learning (TRL) RLOO trainer}. We use two samples per target, learning rate $10^{-6}$, and KL coefficient $\beta=0.05$; Table~\ref{tab:rl-implementation-settings} records the training duration. The estimator is unclipped, as in the cited formulation. At the on-policy sampling point, define the KL-shaped return and its baseline by
\begin{equation}
\begin{gathered}
\mathcal R_i=r_i-\beta\log\frac{p_\theta(\mathbf s_i\mid\mathbf c^\star)}{p_{\mathrm{ref}}(\mathbf s_i\mid\mathbf c^\star)},\\
 A_i^{\mathrm{RLOO}}=\mathcal R_i-\frac1{k-1}\sum_{j\ne i}\mathcal R_j,\quad k\ge2.
\end{gathered}
\end{equation}
The other sequences are independent of sequence $i$ conditional on the target, so their mean is a valid score-function baseline. The update is
\begin{equation}
\widehat{\nabla_\theta\mathcal J}_{\mathrm{RLOO}}=\frac1k\sum_iA_i^{\mathrm{RLOO}}\sum_{t=1}^{L_i}\nabla_\theta\log p_\theta(s_{i,t}\mid\mathbf c^\star,\mathbf s_{i,<t}).
\label{eq:supp-rloo}
\end{equation}
It sums token scores without standard-deviation normalization or length division. Writing $\overline{\mathcal R}=k^{-1}\sum_i\mathcal R_i$ for the group mean, $A_i^{\mathrm{RLOO}}=\frac{k(\mathcal R_i-\overline{\mathcal R})}{k-1}$, so the advantage can be computed from one group sum. The update is on-policy and unclipped.

\subsubsection{SetPO}

SetPO augments a normalized task advantage with marginal set diversity~\citep{li2026setpo}. We use the GRPO-based SetPO variant and its leave-one-out semantic-diversity construction, following the~\href{https://github.com/chenyili0818/SetPO}{official SetPO implementation}. For a symmetric similarity $K_{ij}\in[0,1]$, its empirical diversity is
\begin{equation}
\begin{gathered}
m_i=\frac1{k-1}\sum_{j\ne i}K_{ij},\\
 \psi(z)=-\log(1+z),\\
 D(\mathcal S)=\frac1k\sum_i\psi(m_i).
\end{gathered}
\end{equation}
Deleting candidate $i$ changes both the candidate count and each remaining local-mass denominator:
\begin{equation}
\begin{gathered}
m_j^{(-i)}=\frac{\sum_{\ell\ne i,j}K_{j\ell}}{k-2},\\
 d_i=D(\mathcal S)-\frac1{k-1}\sum_{j\ne i}\psi(m_j^{(-i)}),\quad k\ge3.
\end{gathered}
\end{equation}
With diversity weight $\lambda_{\mathrm{SetPO}}=0.05$, the augmented advantage is $A_i^{\mathrm{SetPO}}=\bar A_i+\lambda_{\mathrm{SetPO}}d_i$. Our SetPO comparison uses its GRPO-based formulation: this advantage enters Equation~\ref{eq:supp-grpo} without further standardization. For nonzero sequence embeddings $\mathbf e_i$ from Qwen3-Embedding-0.6B (0.6-billion-parameter embedding model), the clipped cosine similarity is~\citep{li2026setpo}
\begin{equation}
K_{ij}=\operatorname{clip}\!\left(\frac{\mathbf e_i^{\mathsf T}\mathbf e_j}{\|\mathbf e_i\|_2\|\mathbf e_j\|_2},0,1\right).
\end{equation}
Pairwise similarities and row sums suffice to compute all deletion margins in $O(k^2)$ operations. The following section derives SMCO by applying marginal credit to property and validity rewards.

\subsection{Setwise Marginal Credit Optimization}

Inspired by SetPO's marginal set-credit principle~\citep{li2026setpo}, SMCO combines physical set rewards, fixed-cardinality credit, and group-normalized advantages. The rewards measure stiffness matching and binary validity; null-slot comparisons assign credit to individual candidates at unchanged cardinality; and normalized credit channels supply the learning signal for a GSPO sequence-level update~\citep{zheng2025gspo}. The derivation below first establishes raw marginal credit, then distinguishes it from the normalized, clipped training surrogate.

\subsubsection{Set rewards and exact marginal contributions}
\label{app:set-rewards}

As in the main paper, let $v_i^{\mathrm{val}}\in\{0,1\}$ equal one if candidate $i$ passes all validity checks and zero otherwise. The checks cover parsing, legal nodes and struts, periodic connectivity after Pmmm expansion, and successful FEM evaluation.

For a successful candidate, FEM returns $\widehat{\mathbf c}_i=\mathbf c(\mathcal T_i)$. We compute $\operatorname{NRMSE}^{\mathrm{RL}}_i$ against the target $\mathbf c^\star$, normalizing each component error by the width of that component's training-set 5th--95th percentile interval for training stability. Evaluation uses the min--max ranges in Section~\ref{app:metrics}. We set $q_i=\exp(-\operatorname{NRMSE}^{\mathrm{RL}}_i/\tau_u)$ when $v_i^{\mathrm{val}}=1$, with temperature $\tau_u>0$, and $q_i=0$ otherwise.

For smoothing temperature $\tau_b>0$, the two set rewards in the main paper are
\begin{equation}
\begin{gathered}
R_{\mathrm{fit}}(\mathcal S)=\tau_b\log\!\left[\frac1k\sum_{j=1}^k e^{q_j/\tau_b}\right],\\
 R_{\mathrm{val}}(\mathcal S)=\frac1k\sum_{j=1}^k v_j^{\mathrm{val}}.
\label{eq:supp-rewards}
\end{gathered}
\end{equation}
For $q_{\max}=\max_j q_j$, the log-sum-exp bounds give
\begin{equation}
\begin{gathered}
q_{\max}-\tau_b\log k\le R_{\mathrm{fit}}(\mathcal S)\le q_{\max},\\
 0\le R_{\mathrm{fit}}(\mathcal S)\le1.
\end{gathered}
\end{equation}
Thus $R_{\mathrm{fit}}\to q_{\max}$ as $\tau_b\to0$. The finite-temperature derivative distributes sensitivity across the candidates:
\begin{equation}
\frac{\partial R_{\mathrm{fit}}}{\partial q_i}
=\frac{e^{q_i/\tau_b}}{\displaystyle\sum_{j=1}^{k}e^{q_j/\tau_b}}.
\end{equation}
This reward targets multi-sample quality~\citep{tang2025inference,walder2025pkpo}.

Replace slot $i$ by a null candidate with $q_i=v_i^{\mathrm{val}}=0$ to obtain $\mathcal S^{0,i}$. This keeps the group size $k$ fixed. The null slot contributes $e^0=1$ to the exponential sum. Writing $Z=\sum_j e^{q_j/\tau_b}$ gives the exact marginal rewards
\begin{align}
\Delta_i^{(\mathrm{fit})}&=R_{\mathrm{fit}}(\mathcal S)-R_{\mathrm{fit}}(\mathcal S^{0,i})=\tau_b\log\frac{Z}{Z-e^{q_i/\tau_b}+1},\label{eq:supp-fit-margin}\\
\Delta_i^{(\mathrm{val})}&=R_{\mathrm{val}}(\mathcal S)-R_{\mathrm{val}}(\mathcal S^{0,i})=\frac{v_i^{\mathrm{val}}}{k}.\label{eq:supp-val-margin}
\end{align}
Both margins are nonnegative. A slot with zero score has zero margin in that channel, and equal $(q_i,v_i^{\mathrm{val}})$ pairs receive equal margins, including repeated structures. These properties follow from the physical rewards and fixed null baseline; they do not require pairwise sequence similarities.

\subsubsection{On-policy credit identity}

For fixed $\mathbf c^\star$, independent sampling gives $p_\theta(\mathcal S\mid\mathbf c^\star)=\prod_i p_\theta(\mathbf s_i\mid\mathbf c^\star)$. Assuming differentiation and expectation can be interchanged, the score-function identity yields
\begin{equation}
\begin{aligned}
&\nabla_\theta\mathbb E_{\mathcal S\sim p_\theta^k}[R_h(\mathcal S)]\\
&=\mathbb E\!\left[R_h(\mathcal S)\sum_{i=1}^k\nabla_\theta\log p_\theta(\mathbf s_i\mid\mathbf c^\star)\right],\\
& h\in\{\mathrm{fit},\mathrm{val}\}.
\end{aligned}
\end{equation}
Let $\mathcal S_{-i}$ denote the other $k-1$ rollout slots. Conditional on these sequences, $R_h(\mathcal S^{0,i})$ is independent of $\mathbf s_i$. Its score expectation vanishes:
\begin{align}
&\mathbb E\!\left[R_h(\mathcal S^{0,i})\nabla_\theta\log p_\theta(\mathbf s_i\mid\mathbf c^\star)\mid\mathcal S_{-i}\right]\nonumber\\
&\hspace{1cm}=R_h(\mathcal S^{0,i})\sum_{\mathbf s_i}p_\theta(\mathbf s_i\mid\mathbf c^\star)\nabla_\theta\log p_\theta(\mathbf s_i\mid\mathbf c^\star)=0.
\end{align}
Subtracting these zero-expectation terms establishes
\begin{equation}
\nabla_\theta\mathbb E[R_h(\mathcal S)]=\mathbb E\!\left[\sum_{i=1}^k\Delta_i^{(h)}\nabla_\theta\log p_\theta(\mathbf s_i\mid\mathbf c^\star)\right].
\label{eq:supp-credit-identity}
\end{equation}
The null-slot reward serves as a candidate-independent baseline, analogous to leave-one-out baselines~\citep{ahmadian2024back,li2026setpo}. The identity holds for raw on-policy margins and extends linearly to fixed weighted sums of $R_{\mathrm{fit}}$ and $R_{\mathrm{val}}$.

\subsubsection{Normalized advantages and the GSPO surrogate}

To control the relative influence of credit channels with different scales and obtain a centered sequence-level learning signal, we independently standardize the two margin channels, then combine and standardize them within the target:
\begin{equation}
\begin{gathered}
A_i^{(h)}=\mathcal N_i(\boldsymbol\Delta^{(h)}),\\
 \widetilde A_i=A_i^{(\mathrm{fit})}+\lambda_{\mathrm{val}}A_i^{(\mathrm{val})},\\
 \widehat A_i^{\mathrm{set}}=\mathcal N_i(\widetilde{\mathbf A}).
\label{eq:supp-set-advantage}
\end{gathered}
\end{equation}
Following Group Reward-Decoupled Normalization Policy Optimization (GDPO)~\citep{liu2026gdpo}, we normalize reward channels separately. Our second normalization is within each target group; GDPO's final normalization is over the batch. The nonnegative validity weight $\lambda_{\mathrm{val}}$ acts on standardized channels.

GDPO informs the construction of the advantages above, while GSPO supplies the length-normalized sequence ratio and clipped policy update~\citep{zheng2025gspo}. Substituting Equation~\ref{eq:supp-set-advantage} into the GSPO objective gives
\begin{equation}
\mathcal J_{\mathrm{SMCO}}(\theta)=\mathbb E_{\substack{\mathbf c^\star\sim\mathcal D_{\mathrm{target}}\\\mathcal S\sim p_{\theta_{\mathrm{old}}}^k}}\!\left[\frac1k\sum_{i=1}^k\mathcal C\!\left(\eta_i(\theta),\widehat A_i^{\mathrm{set}}\right)\right].
\label{eq:supp-set-objective}
\end{equation}
At $\theta=\theta_{\mathrm{old}}$, with clipping inactive,
\begin{equation}
\nabla_\theta\mathcal J_{\mathrm{SMCO}}=\mathbb E\!\left[\frac1k\sum_i\frac{\widehat A_i^{\mathrm{set}}}{L_i}\sum_{t=1}^{L_i}\nabla_\theta\log p_\theta(s_{i,t}\mid\mathbf c^\star,\mathbf s_{i,<t})\right].
\end{equation}
Group normalization changes the credit scale, length normalization introduces $1/L_i$, and clipping limits subsequent updates. Equation~\ref{eq:supp-set-objective} is a normalized, clipped surrogate of the raw-reward objective. All tokens in a sequence share its advantage and sequence-ratio clipping decision~\citep{zheng2025gspo}.

\paragraph{Implementation.}
For every target, sample $k$ sequences and store their non-padding masks and old token log probabilities. Decode each candidate, run the validity checks, and evaluate eligible structures once with ae108. Store $v_i^{\mathrm{val}}$, compute $\operatorname{NRMSE}^{\mathrm{RL}}_i$ for successful candidates, and set failed candidates to $q_i=0$. Compute Equation~\ref{eq:supp-fit-margin} as the difference of two log-sum-exp evaluations, replacing the selected logit by zero in the second, to avoid exponential overflow and subtractive cancellation. Normalize the margin channels, freeze the resulting advantages, and maximize Equation~\ref{eq:supp-set-objective}. FEM values are reused when recomputing group rewards with each candidate's scores set to zero. Invalid rollouts retain their slots, and all-equal groups contribute zero policy advantage. Sampling probabilities used in the ratio must match the rollout distribution, including any temperature or support restriction.

\section{The ae108 solver}
\label{app:solver}

This section specifies the common physical evaluator used for dataset labeling and generated candidates. Under Pmmm symmetry and linear elasticity, the effective stiffness matrix has the orthotropic form~\citep{zheng2023unifying}
\begin{equation}
\mathbf{C}(\mathcal{T})=
\begin{bmatrix}
C_{11} & C_{12} & C_{13} & 0 & 0 & 0 \\
C_{12} & C_{22} & C_{23} & 0 & 0 & 0 \\
C_{13} & C_{23} & C_{33} & 0 & 0 & 0 \\
0 & 0 & 0 & C_{44} & 0 & 0 \\
0 & 0 & 0 & 0 & C_{55} & 0 \\
0 & 0 & 0 & 0 & 0 & C_{66}
\end{bmatrix}.
\label{eq:stiffness-matrix}
\end{equation}

\subsection{Beam model and density control}

We follow the linear computational-homogenization setting of UniTruss~\citep{zheng2023unifying}, implemented with ae108~\citep{mechanics2020ae108}, and the periodic-network formulation of~\citet{glaesener2020continuum}. The representative cell is $[0,1]^3$, with volume $V_{\mathrm{cell}}=1$. Struts are circular, linear-elastic Timoshenko beams with base Young's modulus $E=1$, Poisson ratio $\nu=0.3$, and shear modulus $G=\frac{E}{2(1+\nu)}$. Their common radius $r$ is adjusted independently for each structure to impose relative density $\rho=0.15$.

Boundary struts can appear as multiple translated copies in the closed-cell graph. Let $\mu_e$ be the multiplicity of strut $e$ under lattice translation and let $w_e=\frac{1}{\mu_e}$. With strut length $\ell_e$, density and radius are evaluated using the same periodic weights:
\begin{equation}
\begin{gathered}
\rho=\frac{\pi r^2}{V_{\mathrm{cell}}}\sum_{e\in\mathcal E}w_e\ell_e,\\
 r=\sqrt{\frac{\rho V_{\mathrm{cell}}}{\pi\sum_{e\in\mathcal E}w_e\ell_e}}.
\label{eq:supp-radius}
\end{gathered}
\end{equation}
The circular section has cross-sectional area $A=\pi r^2$, second area moments $I_y=I_z=\frac{\pi r^4}{4}$, and torsional moment $J=\frac{\pi r^4}{2}$. For circular sections,~\citet{cowper1966shear} gives the shear coefficient $k_{\mathrm{sh}}=\frac{6(1+\nu)}{7+6\nu}$.

\subsection{Periodic equilibrium and effective stiffness}

Each beam node has translation and rotation degrees of freedom. For macroscopic infinitesimal strain $\overline{\boldsymbol\epsilon}$, write the nodal displacement as $\mathbf u(\mathbf x)=\overline{\boldsymbol\epsilon}\mathbf x+\widetilde{\mathbf u}(\mathbf x)$. Lattice-equivalent boundary points obey
\begin{equation}
\begin{gathered}
\mathbf u(\mathbf x^+)-\mathbf u(\mathbf x^-)=\overline{\boldsymbol\epsilon}(\mathbf x^+-\mathbf x^-),\\
 \boldsymbol\varphi(\mathbf x^+)=\boldsymbol\varphi(\mathbf x^-).
\label{eq:supp-periodic}
\end{gathered}
\end{equation}
Here $\mathbf x^+$ and $\mathbf x^-$ are lattice-equivalent positions, and $\boldsymbol\varphi$ denotes the nodal rotation vector. The fluctuation $\widetilde{\mathbf u}$ is periodic, and one representative node is fixed in translation to remove rigid translation. Solving the constrained beam equilibrium minimizes the weighted cell energy. Let $\mathbf z$ collect the independent fluctuation and rotation degrees of freedom, and define the engineering-strain vector
\begin{equation}
\mathbf e=(\overline\epsilon_{11},\overline\epsilon_{22},\overline\epsilon_{33},2\overline\epsilon_{23},2\overline\epsilon_{13},2\overline\epsilon_{12})^{\mathsf T}.
\end{equation}
For linear beams, the constrained energy is quadratic. Partitioning its Hessian with respect to $\mathbf e$ and $\mathbf z$ gives
\begin{equation}
\begin{gathered}
W^\star(\mathbf e)=\min_{\mathbf z}\frac{1}{2V_{\mathrm{cell}}}\begin{bmatrix}\mathbf e\\\mathbf z\end{bmatrix}^{\mathsf T}\begin{bmatrix}H_{ee}&H_{ez}\\H_{ze}&H_{zz}\end{bmatrix}\begin{bmatrix}\mathbf e\\\mathbf z\end{bmatrix},\\
\mathbf C=\frac{H_{ee}-H_{ez}H_{zz}^{-1}H_{ze}}{V_{\mathrm{cell}}}.
\label{eq:supp-homogenization}
\end{gathered}
\end{equation}
The blocks $H_{ee}$, $H_{ez}$, $H_{ze}$, and $H_{zz}$ are the strain, cross, and fluctuation blocks of the constrained energy Hessian; $H_{ee}\in\mathbb R^{6\times6}$. Here $H_{zz}^{-1}H_{ze}$ denotes a linear solve after the boundary and translation constraints have been applied. The relaxed energy satisfies $W^\star(\mathbf e)=\tfrac12\mathbf e^{\mathsf T}\mathbf C\mathbf e$. This is the linearized energy-condensation form of periodic homogenization~\citep{glaesener2020continuum}. Symmetric shear entries each carry one half of the engineering shear, consistent with the evaluator's conversion of its displacement-gradient tangent to a $6\times6$ Voigt matrix.

Pmmm symmetry eliminates normal--shear and off-diagonal shear couplings. We extract the nine remaining entries in the main-paper order
\begin{equation}
\mathbf c(\mathcal T)=(C_{11},C_{22},C_{33},C_{12},C_{13},C_{23},C_{44},C_{55},C_{66}).
\end{equation}
With $E=1$, the reported entries are effective stiffnesses normalized by the base material's Young's modulus.

\paragraph{Numerical evaluation.}
We solve periodic equilibrium with the Portable, Extensible Toolkit for Scientific Computation (PETSc) and a lower--upper (LU) factorization linear solver via MUltifrontal Massively Parallel sparse direct Solver (MUMPS). Before the solve, we check finite coordinates, nonzero strut lengths, connectivity, and periodic pairing. Successful solves return the Voigt matrix and nine-component stiffness vector. Failed solves count as invalid candidates.

\section{Metric definitions and computation}
\label{app:metrics}

Adapting the evaluation dimensions of MetamatBench~\citep{chen2025metamatbench} to stiffness-conditioned inverse design, we define four evaluation categories---Accuracy, Diversity, Validity, and Effectiveness---alongside Representation Support ratio and target success rate. Whereas MetamatBench defines separate prediction accuracy, generation validity and diversity, nearest-neighbor conditional effectiveness, and efficiency perspectives, we evaluate conditional stiffness matching directly through FEM-verified Accuracy metrics and report Mean Evaluation Time (MET) under Effectiveness.

Let $\mathcal D_{\mathrm{all}}$ be the full dataset of 1,492,505 canonical trusses. For method $b$, let $\mathcal D_b^{\mathrm{used}}\subseteq\mathcal D_{\mathrm{all}}$ contain the structures admitted by its native representation and adapter checks (supported vertex-coordinate degrees of freedom, edge connectivity, and topology complexity) into its training or evaluation loader. Representation Support ratio measures the share of canonical structures admitted before generation, whereas candidate validity measures whether sampled outputs pass structural and FEM checks:
\begin{equation}
\operatorname{SupportRatio}(b)
=\frac{\left|\mathcal D_b^{\mathrm{used}}\right|}{\left|\mathcal D_{\mathrm{all}}\right|}\times100\%.
\label{eq:supp-representation-support}
\end{equation}

Summing the admitted counts across the training, validation, and test splits yields $\left|\mathcal D_b^{\mathrm{used}}\right| = 960{,}195$ for UniTruss, $136{,}736$ for GraphMetaMat, and $532{,}517$ for TrussGPT out of $\left|\mathcal D_{\mathrm{all}}\right| = 1{,}492{,}505$, giving the Representation Support ratios in Table~\ref{tab:inverse-design}.

\paragraph{Accuracy (NMAE, NRMSE, and $R^2$).}
For each target with a selected FEM-successful response, indexed by $n=1,\ldots,N$, let $\mathbf c^{\star(n)}$ be the requested stiffness and $\widehat{\mathbf c}^{(n)}$ the selected FEM response. Their components $c_j^{\star(n)}$ and $\widehat c_j^{(n)}$, $j=1,\ldots,9$, follow the main-paper order. For evaluation, $R_j>0$ is the frozen difference between the maximum and minimum of component $j$ in the training split. The normalized component error is
\begin{equation}
d_{n,j}=\frac{\left|\widehat c_j^{(n)}-c_j^{\star(n)}\right|}{R_j}.
\end{equation}
We compute normalized root mean square error (NRMSE) and normalized mean absolute error (NMAE) for each target as
\begin{equation}
\begin{gathered}
\operatorname{NRMSE}_n=\sqrt{\frac19\sum_{j=1}^9d_{n,j}^2},\\
 \operatorname{NMAE}_n=\frac19\sum_{j=1}^9d_{n,j},\\
 e_{\infty,n}=\max_j d_{n,j}.
\end{gathered}
\end{equation}
The reported NRMSE and NMAE are arithmetic means of these per-target values over the $N$ targets with a selected FEM-successful response:
\begin{equation}
\begin{gathered}
\operatorname{NMAE}=\frac{1}{N}\sum_{n=1}^{N}\operatorname{NMAE}_n,\\
\operatorname{NRMSE}=\frac{1}{N}\sum_{n=1}^{N}\operatorname{NRMSE}_n.
\end{gathered}
\end{equation}
We compute the coefficient of determination ($R^2$) across FEM-successful targets for each stiffness component and report their arithmetic mean:
\begin{equation}
R^2=\frac19\sum_{j=1}^{9}\left(1-\frac{\sum_{n=1}^{N}(\widehat c_j^{(n)}-c_j^{\star(n)})^2}{\sum_{n=1}^{N}(c_j^{\star(n)}-\bar c_j^\star)^2}\right),
\end{equation}
where $\bar c_j^\star=N^{-1}\sum_{n=1}^{N}c_j^{\star(n)}$.

\paragraph{Diversity (Coverage Recall and Coverage Precision).}
We instantiate the coverage recall and coverage precision of MetamatBench~\citep{chen2025metamatbench} using node geometry. Let $\{\mathbf P_i\}_{i=1}^{N_{\mathrm{val}}}$ denote the FEM-successful generated structures and $\{\mathbf P_r^\star\}_{r=1}^{N_{\mathrm{ref}}}$ denote $N_{\mathrm{ref}}=1{,}000$ test reference structures sampled with seed 17. For two structures with equal node counts, $D(\mathbf P,\mathbf Q)$ is the minimum mean Euclidean node distance under one-to-one node matching in the unit cell $[0,1]^3$; unequal node counts give $D(\mathbf P,\mathbf Q)=\infty$. With distance threshold $\epsilon_{\mathrm{cov}}=0.2$, coverage recall and coverage precision are
\begin{equation}
\begin{aligned}
\operatorname{COV}_{\mathrm{R}}&=\frac{100\%}{N_{\mathrm{ref}}}\left|\left\{\begin{gathered}r\in\{1,\ldots,N_{\mathrm{ref}}\}:\\
\exists i\in\{1,\ldots,N_{\mathrm{val}}\},\\ D(\mathbf P_r^\star,\mathbf P_i)\le\epsilon_{\mathrm{cov}}\end{gathered}\right\}\right|,\\
\operatorname{COV}_{\mathrm{P}}&=\frac{100\%}{N_{\mathrm{val}}}\left|\left\{\begin{gathered}i\in\{1,\ldots,N_{\mathrm{val}}\}:\\
\exists r\in\{1,\ldots,N_{\mathrm{ref}}\},\\ D(\mathbf P_i,\mathbf P_r^\star)\le\epsilon_{\mathrm{cov}}\end{gathered}\right\}\right|.
\end{aligned}
\end{equation}
The comparison retains duplicate outputs and compares node positions without edges, rotation alignment, or rescaling.

\paragraph{Validity (Joint Dangling Restriction, Connectivity, Symmetry, Periodicity, and FEM Checks).}
Adapting the four structural validity levels of MetamatBench~\citep{chen2025metamatbench} into a strict joint eligibility gate (Section~\ref{app:external-baseline-protocol}), a generated candidate is valid ($v_i^{\mathrm{val}}=1$) if and only if it passes parsing and simultaneously satisfies: (1) dangling restriction, requiring unique quantized nodes, legal nonduplicate struts, and minimum node degree two in both the expanded cell and the periodic quotient graph so no dangling nodes occur; (2) connectivity, requiring a single connected graph in the unit cell and periodic quotient; (3) symmetry, requiring Pmmm closure across the unit cell; (4) periodicity, requiring a periodic quotient graph with winding rank three across all three lattice directions; and (5) successful FEM stiffness evaluation in ae108. Let $N_{\mathrm{gen}}>0$ count all requested candidate slots, including generation failures, and $N_{\mathrm{valid}}$ count those with $v_i^{\mathrm{val}}=1$. Let $N_{\mathrm{req}}>0$ count requested targets and $N_{\mathrm{succ}}$ count targets with at least one valid candidate. The validity measures are
\begin{equation}
\begin{gathered}
\operatorname{CandidateValidity}=\frac{N_{\mathrm{valid}}}{N_{\mathrm{gen}}}\times100\%,\\
\operatorname{TargetSuccessRate}=\frac{N_{\mathrm{succ}}}{N_{\mathrm{req}}}\times100\%.
\end{gathered}
\end{equation}
Single-candidate tables report $\operatorname{CandidateValidity}$, whereas best-of-$k$ rows in Table~\ref{tab:inverse-design} report $\operatorname{TargetSuccessRate}$ under the Validity column (at $k=1$, the two quantities coincide). Failures remain in the denominators. For Accuracy averages, $N=N_{\mathrm{succ}}>0$; targets without a valid response have no stiffness error to aggregate.

\paragraph{Effectiveness (Mean Evaluation Time).}
Mean evaluation time (MET; reported in ms/target as Time) measures the average elapsed wall-clock time per requested target from receiving input target $\mathbf c^{\star(n)}$ to returning the output candidate:
\begin{equation}
\operatorname{MET}=\frac{1}{N_{\mathrm{req}}}\sum_{n=1}^{N_{\mathrm{req}}}t_n.
\end{equation}
Single-candidate ($k=1$) evaluation requests one output per target; its timing $t_n$ covers the native target-to-output generation or search procedure and excludes model loading and post-generation FEM evaluation. Best-of-$k$ ($k>1$) evaluation requests $k$ candidates per target and selects the valid candidate with the lowest NRMSE using the same frozen scales and selection rule across compared models; all best-of-$k$ timings $t_n$ include candidate generation and FEM solution time across the $k$-candidate group while excluding one-time model loading.

\section{Detailed experimental settings}
\label{app:settings}

\subsection{External baseline training and adaptation}
\label{app:external-baseline-protocol}

We retrain UniTruss, GraphMetaMat, TrussGPT, and MACE on the current dataset~\citep{zheng2023unifying,maurizi2025graphmetamat,lin2026trussgpt,grega2024energy}. UniTruss, GraphMetaMat, and TrussGPT follow their official training recipes, whereas MACE retains its official equivariant forward architecture ($\ell_{\max}=4$, 32 hidden and 16 readout irreducible representations, correlation order 3, two message-passing layers, and a positive-semidefinite $6\times6$ Mandel head) with training and inverse optimization adapted to the current dataset (Table~\ref{tab:external-baseline-protocol}). Specifically, MACE converts Voigt labels to Mandel form (doubling shear diagonals) and trains with 64-graph microbatches, 4-step gradient accumulation, AdamW (learning rate $10^{-3}$, AMSGrad, weight decay $10^{-8}$), gradient clipping at 10, and graph-normalized matrix loss for up to 50,000 updates with patience 50 and full-validation mean squared error (MSE) checks every 1,000 updates. All baselines use stiffness labels recomputed with ae108 at $E=1$, $\nu=0.3$, and relative density $\rho=0.15$, under the physical protocol in Section~\ref{app:solver}. Training uses the subset of the training split admitted by each method's representation and adapter; Table~\ref{tab:external-baseline-protocol} gives the resulting counts and adaptation rules. Checkpoints are selected on the current dataset's validation split using each baseline's own validation metric. Evaluation requests the target stiffness vectors of all 69,262 structures in the test split.

\paragraph{Stiffness conditioning.}
All three generative baselines (UniTruss, GraphMetaMat, and TrussGPT) use the main-paper component order for the nine stiffness inputs. A common conditioning architecture standardizes each component as $(c_j-\mu_j)/\sigma_j$ using frozen training-set means and standard deviations, and produces nine 1,024-dimensional embeddings. Each generative baseline trains its own conditioner weights and projects these embeddings into its native interface, as detailed in Table~\ref{tab:external-baseline-protocol}. UniTruss additionally reorders the target to $(C_{11},C_{12},C_{13},C_{22},C_{23},C_{33},C_{44},C_{55},C_{66})$ for its native property predictor and latent-search objective. By contrast, MACE is an unconditioned forward stiffness predictor; target stiffness enters only during inverse optimization. Input standardization is separate from the component-wise max--min normalization used for evaluation errors in Section~\ref{app:metrics}.

\begin{table*}[t]
\centering
\caption{Method-specific baseline adaptation and generation settings. Training counts are measured after admission within the 1,336,666-structure training split. Search budgets describe each native target-to-output procedure.}
\label{tab:external-baseline-protocol}
\small
\setlength{\tabcolsep}{4pt}
\renewcommand{\arraystretch}{1.12}
\begin{tabularx}{\textwidth}{@{}>{\raggedright\arraybackslash}p{0.145\textwidth}>{\raggedright\arraybackslash}p{0.305\textwidth}>{\raggedright\arraybackslash}p{0.22\textwidth}>{\raggedright\arraybackslash}X@{}}
\toprule
Method & Training data and structural adapter & Nine-component stiffness (C9) interface & Generation or search budget \\
\midrule
UniTruss & 856,932 structures from the UniTruss-source subset. Decode the native 27-node adjacency and coordinate offsets; retain active nodes and expand the octant to the full cell. & Mean-pool the nine embeddings and project to a 48-dimensional latent initializer; retain the native property predictor for search. & 100 latent initializations, each optimized for 1,200 steps. \\
\addlinespace
GraphMetaMat & 123,388 structures. Admit connected tetrahedral graphs with 3--4 nodes that can be mapped to the native action space with coordinate displacement at most 0.05 in native coordinates and at most one edge deletion; tessellate and relabel the adapted structures. & Mean-pool the nine embeddings and project to the native 256-dimensional policy condition. & 128 Monte Carlo tree-search runs with exploration coefficient $c_{\mathrm{puct}}=2.5$. \\
\addlinespace
TrussGPT & 479,920 structures. Require compatibility with the fixed 15-node octant and an exact fold--expand round trip. Decode adjacency through the native tokenizer and expand to the full cell. & Project the nine embeddings to 768-dimensional prefix tokens for the autoregressive designer. & Autoregressive sampling with temperature 1.2 and top-$p=0.9$; additional best-of-$k$ sampling is also evaluated. \\
\addlinespace
MACE & 1,336,666 structures. Decode Q1025 geometry, collapse periodic vertex and translated beam copies, and supply both directed edge orientations with constant node attributes, edge directions and lengths, and density-preserving beam radii ($\rho=0.15$). & Unconditioned forward surrogate predicts a positive-semidefinite $6\times6$ Mandel stiffness matrix; target stiffness enters via nine-component MSE (normalized by training-set max--min ranges) during inverse optimization. & Adapted inverse optimization: retrieve 8 nearest training starts (by normalized nine-component stiffness) with distinct topology hashes; fixing edge topology and reflection-plane coordinates, optimize independent Pmmm lower-octant node representatives for 50 Adam steps at learning rate $10^{-3}$ while updating differentiable density-preserving radii at each step; select 1 candidate by surrogate normalized MSE before FEM. \\
\bottomrule
\end{tabularx}
\end{table*}

\paragraph{Output checks and candidate selection.}
TrussGPT rejects out-of-vocabulary token sequences and empty decoded edge sets; its adjacency threshold is 0.6. UniTruss uses an adjacency threshold of 0.5 and rejects empty decoded structures. GraphMetaMat maps native coordinates from $[-1,1]^3$ to $[0,1]^3$ and rejects empty graphs or malformed coordinates. The three generative adapters project expanded coordinates to the common integer grid, whereas MACE outputs continuous full-cell graphs directly from Pmmm coordinate optimization; all baseline outputs undergo the common checks for unique nodes, legal nonduplicate edges, symmetry consistency, physical connectivity, minimum node degree of two, and a connected periodic quotient with minimum degree two and winding rank three.

The periodic quotient graph identifies lattice-equivalent boundary nodes and labels each edge with the integer cell offset between its endpoints~\citep{gao2021crystal}. Our implementation maps upper-boundary coordinates to the corresponding lower boundary and records their cell shifts. Graph traversal accumulates these shifts; each non-tree edge closes a cycle with a net translation. The rank of the matrix of cycle translations gives the periodic dimensionality~\citep{gao2021crystal}, called winding rank in our implementation. We require one connected quotient component, minimum degree two (counting a self-loop twice), and rank three, computed with singular-value tolerance $10^{-9}$.

A candidate is valid only after successful FEM evaluation. Native search ranks its internal proposals using the method's own objective; when multiple output candidates are evaluated by FEM for a target, the final response is the valid candidate with the lowest NRMSE. Failed requests remain in the validity denominator.

\subsection{TrussOrbit model and optimization settings}

Table~\ref{tab:detailed-settings} reports the model, training schedule, SMCO hyperparameters, and rollout sampling settings. Table~\ref{tab:rl-implementation-settings} gives the configurations used for the policy-objective comparisons. Training group sizes and optimizer settings vary by policy objective.

\begin{table*}[t]
\centering
\caption{Detailed model, training, and sampling settings.}
\label{tab:detailed-settings}
\footnotesize
\setlength{\tabcolsep}{3pt}
\begin{tabularx}{\textwidth}{@{}>{\raggedright\arraybackslash}p{0.12\textwidth}>{\raggedright\arraybackslash}p{0.38\textwidth}>{\raggedright\arraybackslash}X@{}}
\toprule
Stage & Parameter & Setting \\
\midrule
Model & Transformer & 16 blocks; 16 heads; hidden size 1,024; context 1,536 tokens \\
Pretraining & Steps; learning rate; warm-up; weight decay & 200,000; $10^{-4}$; 6,000 steps; 0.01 \\
SFT & Steps; learning rate; schedule & 200,000; $3\times10^{-5}$; conditioner-only 20,000, then joint 180,000 steps \\
SMCO & Steps; learning rate; initialization & 2,000; $2\times10^{-6}$; conditional SFT checkpoint \\
SMCO & Batch; candidates $k$ & 32; 32 per target \\
SMCO & $\tau_u$ & $0.05$ \\
SMCO & $\tau_b$ & $0.05$ \\
SMCO & $\lambda_{\mathrm{val}}$ & $0.5$ \\
SMCO & Clip $(\epsilon_{\mathrm l},\epsilon_{\mathrm h})$ & $(0.001,0.001)$ \\
SMCO & Advantage $\varepsilon_A$ & $10^{-12}$ \\
Rollout & Temperature; top-$p$; top-$k$ & $1.0$; $1.0$; $-1$ \\
Rollout & Training candidate budget & $k=32$ \\
Evaluation & Sampling budget & Main comparison: $k\in\{1,16,256\}$; scaling ablation: $k\in\{1,2,4,8,16,32\}$ \\
Evaluation & Token limits & 1,536 context; 1,024 codec limit \\
Compute & Hardware; software & 4 NVIDIA A100 80 gigabyte (GB) graphics processing units (GPUs); veRL/HybridFlow~\citep{sheng2025hybridflow}, SGLang (structured language model program execution runtime)~\citep{zheng2024sglang}, FlashAttention-2~\citep{dao2023flashattention2} \\
Compute & Wall time & Approx. 6 / 20 / 60 hours for pretraining / SFT / SMCO \\
\bottomrule
\end{tabularx}
\end{table*}

\begin{table*}[t]
\centering
\caption{Policy-optimization settings used in the experiments. Baseline update rules follow the cited methods. The direct-reward control inherits the SMCO settings and changes its advantage formula.}
\label{tab:rl-implementation-settings}
\footnotesize
\setlength{\tabcolsep}{2pt}
\renewcommand{\arraystretch}{1.08}
\begin{tabularx}{\linewidth}{@{}>{\raggedright\arraybackslash}p{0.14\linewidth}>{\raggedright\arraybackslash}p{0.17\linewidth}>{\raggedright\arraybackslash}p{0.18\linewidth}>{\raggedright\arraybackslash}p{0.20\linewidth}>{\raggedright\arraybackslash}X@{}}
\toprule
Method & Prompt batch; group size & Learning rate; duration & KL; clipping & Sampling and method-specific setting \\
\midrule
RLOO~\citep{ahmadian2024back} & 32 prompts; $k=2$ & $10^{-6}$; 2,000 steps & $\beta=0.05$; unclipped & Temperature 1.0; top-$p=1.0$; leave-one-out sequence advantage \\
GRPO~\citep{shao2024deepseekmath} & 32 prompts; $k=5$; mini-batch 256 & $10^{-6}$; 2,000 steps & $\beta=0.001$ (low-variance KL loss); clip $0.2$ & Temperature 1.0; group-normalized scalar reward \\
GSPO~\citep{zheng2025gspo} & 32 prompts; $k=16$; mini-batch 128 & $10^{-6}$; 2,000 steps & No KL loss; clip $(3\times10^{-4},4\times10^{-4})$ & Temperature 1.0; sequence-level ratio \\
SetPO~\citep{li2026setpo} & 32 prompts; $k=6$; mini-batch 32 & $3\times10^{-6}$; 2,000 steps & $\beta=10^{-4}$; clip $0.2$ & Temperature $0.9$; $\lambda_{\mathrm{SetPO}}=0.05$ \\
SMCO & 32 prompts; $k=32$ & $2\times10^{-6}$; 2,000 steps & No KL loss; clip $(0.001,0.001)$ & Temperature 1.0; top-$p=1.0$; $\tau_u=\tau_b=0.05$, $\lambda_{\mathrm{val}}=0.5$ \\
Direct-reward control & 32 prompts; $k=32$ & $2\times10^{-6}$; 2,000 steps & Same as SMCO & Same as SMCO; use $\mathbf A^{\mathrm{direct}}$ in Section~\ref{app:smco-direct-control} \\
\bottomrule
\end{tabularx}
\end{table*}

Checkpoint selection evaluates generated candidates on the validation split with the common validity and stiffness-matching checks. For each method, we retain the checkpoint with the best validation target-level $\operatorname{Hit}_{\ge1}^{(1)}(0.05)$ (defined in Section~\ref{app:multi-solution}); ties are resolved by lower validation NRMSE among successful responses. The selected checkpoint is then evaluated on the test split using the metrics and aggregation rules in Section~\ref{app:metrics}. Policy-objective methods share the test targets, $k=1$ evaluation budget, decoding settings, validity checks, and FEM evaluator; their training batch and rollout group settings are given in Table~\ref{tab:rl-implementation-settings}.

\section{Additional experiments}
\label{app:additional-experiments}

\subsection{Training-set overlap analysis}
\label{app:train-overlap}

We examine whether TrussOrbit repeats structures from the training set or generates unseen canonical structures conditioned on target stiffness. On a randomly sampled 10,000-target subset of the 69,262-target test split, we evaluate single-sample TrussOrbit alongside best-of-16 and best-of-256 selection, where each best-of-$k$ setting selects the FEM-valid candidate with the lowest stiffness NRMSE. Both overlap metrics use decodable canonical graphs as the denominator and compare generated structures, excluding conditioning prefixes, against the training index. The exact duplicate rate measures exact matches of canonical token-sequence hashes, whereas WL4 family overlap measures matches of four-iteration Weisfeiler--Lehman (WL4) graph hashes~\citep{shervashidze2011weisfeiler}, which index coarse structural families rather than exact graph isomorphism. Duplicate and nonduplicate NRMSE average the per-target nine-component root-mean-square stiffness error, with each component normalized by its training-set max--min range, across FEM-valid outputs with and without an exact canonical match in the training set.

Table~\ref{tab:train-overlap} shows that TrussOrbit predominantly generates canonical structures absent from the training set. Exact canonical duplicates account for a small fraction of decodable outputs across all inference budgets, whereas larger candidate pools moderately increase the share of selections matching training-seen WL4 signatures. Within each setting, exact duplicates achieve lower stiffness error than nonduplicates, and expanding the candidate pool substantially lowers NRMSE on nonduplicate structures alongside duplicates. Low conditional stiffness error on this test subset therefore arises predominantly from unseen canonical configurations rather than exact training-set matches.

\begin{table*}[t]
\centering
\caption{Training-set overlap and conditional stiffness error across inference budgets on a randomly sampled 10,000-target subset of the 69,262-target test split.}
\label{tab:train-overlap}
\begin{tabular}{lcccc}
\toprule
Method & \begin{tabular}[b]{@{}c@{}}Exact duplicate\\rate (\%)\end{tabular} & \begin{tabular}[b]{@{}c@{}}WL4 family\\overlap (\%)\end{tabular} & \begin{tabular}[b]{@{}c@{}}Duplicate\\NRMSE\end{tabular} & \begin{tabular}[b]{@{}c@{}}Nonduplicate\\NRMSE\end{tabular} \\
\midrule
TrussOrbit & 2.19 & 56.38 & 0.0269 & 0.0481 \\
best-of-16 & 2.35 & 61.04 & 0.0098 & 0.0220 \\
best-of-256 & 1.93 & 63.18 & 0.0067 & 0.0154 \\
\bottomrule
\end{tabular}
\end{table*}

\subsection{Near-OOD and Far-OOD target selection}
\label{app:ood-targets}

We define the near out-of-distribution (Near-OOD) and far out-of-distribution (Far-OOD) target groups for this study using distance from the training stiffness vectors. Each component is scaled by its frozen training-set max--min range. For a target, let $d$ be the minimum root mean square component difference over all training targets, equivalent to Euclidean distance in the normalized nine-dimensional space divided by three. We fix the 90th and 99th percentiles of validation-to-training distances before grouping test targets, obtaining $q_{90}\approx0.0207661463$ and $q_{99}\approx0.0313501558$ with linear quantile interpolation. Near-OOD contains test targets with $q_{90}<d\le q_{99}$; Far-OOD contains those with $d>q_{99}$.

Before sampling, each target component must lie within its training minimum minus $0.1$ times the component range and its training maximum plus the same amount. This filter removes no targets from the two pools. Using random seed 17, we sample without replacement up to 1,000 targets independently from each group: 1,000 of the 6,009 Near-OOD targets and all 518 Far-OOD targets. Both methods use the same target IDs. The groups cover sparse training regions and limited extrapolation within the existing FEM-labeled test data.

\subsection{Multiple-solution generation}
\label{app:multi-solution}

We evaluate how many topologically distinct structures match each stiffness target within a fixed generation budget. The protocol uses the frozen set of 69,262 test targets, the training-set normalization ranges in Section~\ref{app:metrics}, and the common structural checks and ae108 settings. Table~\ref{tab:multi-solution-hits} reports the results for SFT, SFT+GSPO, SFT+SetPO, and TrussOrbit (SFT+SMCO) at $k=16$.

\subsubsection{Physically matched topology counts}

For target $n$, use the SMCO notation $k$ for the candidate budget, and let $g_{n,i}=1$ indicate that candidate $i$ passes all structural and FEM checks. A matched candidate has $g_{n,i}=1$ and $\operatorname{NRMSE}_{n,i}\le\tau$, where the discrepancy compares its FEM stiffness with the requested target using Section~\ref{app:metrics}. We use $\tau=0.05$ as the primary threshold and $\tau=0.10$ for sensitivity analysis. These thresholds use min--max normalization. Define the matched structures and their number of distinct topologies as
\begin{equation}
\begin{aligned}
\mathcal H_n^{(k)}(\tau)&=\{\mathcal T_{n,i}:1\le i\le k,\ g_{n,i}=1,\ \operatorname{NRMSE}_{n,i}\le\tau\},\\
H_n^{(k)}(\tau)&=\left|\mathcal H_n^{(k)}(\tau)/{\cong}\right|.
\end{aligned}
\label{eq:supp-distinct-hits}
\end{equation}
Here $\cong$ denotes isomorphism of the expanded full-cell undirected graphs after coincident nodes are merged. Four-round WL signatures computed from unlabeled connectivity provide a prefilter~\citep{shervashidze2011weisfeiler}; exact graph-isomorphism checks within each signature group determine the final classes. Each class groups node relabelings and geometric variants with isomorphic connectivity. This test is applied to all matched candidates in the requested group. It counts distinct matched topologies across the group, complementing the stiffness error of the single response selected in best-of-$k$ evaluation.

With $N_{\mathrm{req}}=69{,}262$, the mean number of distinct matched topologies and the fraction of targets with at least $m$ such topologies are
\begin{equation}
\begin{gathered}
\begin{aligned}
\overline H^{(k)}(\tau)&=\frac{1}{N_{\mathrm{req}}}\sum_{n=1}^{N_{\mathrm{req}}}H_n^{(k)}(\tau),\\
\operatorname{Hit}_{\ge m}^{(k)}(\tau)&=\frac{100\%}{N_{\mathrm{req}}}\sum_{n=1}^{N_{\mathrm{req}}}\mathbf 1\{H_n^{(k)}(\tau)\ge m\},\\
 m\in\{1,2,4\}.
\end{aligned}
\label{eq:supp-multi-hit-rates}
\end{gathered}
\end{equation}
Targets without a match contribute zero to both measures. Failed and repeated outputs retain their slots and consume the budget. For the policy comparison, all four models use the same targets, $k=16$, decoding settings, and physical evaluator. The two threshold panels use the same candidate records.

\begin{table}[t]
\centering
\caption{Distinct topology hits at $k=16$. $\operatorname{Hit}_{\ge m}$ counts targets with at least $m$ distinct topologies satisfying the stiffness threshold. All target-level statistics include the complete requested test set. Bold indicates the best value in each metric column within each threshold panel; all ties are highlighted.}
\label{tab:multi-solution-hits}
\small
\setlength{\tabcolsep}{2pt}
\begin{tabularx}{\linewidth}{@{}>{\raggedright\arraybackslash}Xrrrr@{}}
\toprule
Training strategy & $\overline H$ & \shortstack{$\operatorname{Hit}_{\ge1}$\\(\%)} & \shortstack{$\operatorname{Hit}_{\ge2}$\\(\%)} & \shortstack{$\operatorname{Hit}_{\ge4}$\\(\%)} \\
\midrule
\multicolumn{5}{l}{(a) Primary threshold: $\tau=0.05$} \\
SFT & 6.1135 & 97.58 & 91.15 & 71.41 \\
SFT+GSPO & 5.9015 & 97.35 & 90.52 & 68.72 \\
SFT+SetPO & 5.8729 & 97.28 & 88.41 & 65.27 \\
SFT+SMCO (Ours) & \textbf{8.5249} & \textbf{98.68} & \textbf{94.30} & \textbf{85.43} \\
\midrule
\multicolumn{5}{l}{(b) Sensitivity threshold: $\tau=0.10$} \\
SFT & 9.9014 & \textbf{99.99} & 99.32 & 94.06 \\
SFT+GSPO & 9.8421 & 99.23 & 98.56 & 93.77 \\
SFT+SetPO & 9.8753 & 99.02 & 98.35 & 93.12 \\
SFT+SMCO (Ours) & \textbf{12.7586} & \textbf{99.99} & \textbf{99.84} & \textbf{96.27} \\
\bottomrule
\end{tabularx}
\end{table}

At the primary threshold, TrussOrbit yields 39.4\% more distinct matched topologies per target than SFT at the fixed candidate budget. Its advantage persists under the relaxed threshold and extends to targets with several matched alternatives. The tied single-hit rate under the relaxed threshold, together with the higher matched-topology count, shows that TrussOrbit broadens the choice of feasible alternatives even when both methods already find a match.

\subsubsection{Candidate records for reproducibility}

The generation evaluation requires the target identifier and stiffness vector, candidate index in its original generation order, canonical sequence or native structure, expanded node coordinates and connectivity, structural-check outcomes, FEM status and nine-component response, and topology class. Bind each evaluation to the checkpoint, decoding configuration, random seeds, frozen normalization ranges, and requested target list. Retain every requested slot. Full candidate groups supply the topology-hit counts in Equations~\ref{eq:supp-distinct-hits} and~\ref{eq:supp-multi-hit-rates}.

\subsection{Single-candidate target hit rates for external baselines}
\label{app:external-baseline-hits}

Table~\ref{tab:external-baseline-hits} uses $\operatorname{Hit}_{\ge1}^{(k)}(\tau)$ from Equation~\ref{eq:supp-multi-hit-rates} to compare external baselines with TrussOrbit at $k=1$. Each method receives the same 69,262 test targets and produces one output candidate per target using the native generation or search procedure in Section~\ref{app:external-baseline-protocol}. A target is a hit when its candidate passes all structural and FEM checks and has NRMSE at most $\tau$, using the frozen training-set component-wise max--min ranges. Both threshold rates use all requested targets as the denominator; generation failures, invalid structures, FEM failures, and valid outputs above the threshold count as misses. At $k=1$, no candidate selection or topology deduplication is required.

\begin{table}[t]
\centering
\caption{Single-candidate target hit rates over all $N_{\mathrm{req}}=69{,}262$ test targets. Both hit rates are percentages, and higher is better. Bold indicates the best value in each hit-rate column.}
\label{tab:external-baseline-hits}
\small
\setlength{\tabcolsep}{3pt}
\begin{tabularx}{\linewidth}{@{}>{\raggedright\arraybackslash}Xccc@{}}
\toprule
Method & $k$ & \shortstack{$\operatorname{Hit}_{\ge1}@0.05$\\(\%) $\uparrow$} & \shortstack{$\operatorname{Hit}_{\ge1}@0.10$\\(\%) $\uparrow$} \\
\midrule
UniTruss & 1 & 7.42 & 27.62 \\
GraphMetaMat & 1 & 10.99 & 34.41 \\
TrussGPT & 1 & 0.41 & 1.02 \\
TrussOrbit (Ours) & 1 & \textbf{54.88} & \textbf{87.30} \\
\bottomrule
\end{tabularx}
\end{table}

At the primary threshold, TrussOrbit reaches a target hit rate of 54.88\%, compared with 10.99\% for the strongest external baseline, GraphMetaMat (Table~\ref{tab:external-baseline-hits}). Its lead persists under the relaxed threshold. Including every requested target makes this comparison sensitive to both generation failures and insufficient stiffness matching, complementing the error averages over successful responses in the main paper.

\subsection{Crossed ablation of representation and training}
\label{app:crossed-ablation}

Table~\ref{tab:representation-training-ablation} crosses SFT and SFT+SMCO with three edge representations to examine how the effect of policy optimization depends on the representation. Node-pair encoding (labeled VV) directly outputs the coordinates of both strut endpoints; node-index-pair encoding (labeled UV) outputs node-index pairs $(U,V)$; EOTR encodes edge orbits. Each representation has its own pretrained base model and corresponding SFT checkpoint; SMCO continues training from that checkpoint. The comparison shares the training split, backbone architecture, stiffness-conditioning design, Pmmm symmetry expansion, test targets, and evaluation protocol, with metrics and settings in Sections~\ref{app:metrics} and~\ref{app:settings}. Evaluation uses one candidate per target ($k=1$), includes failed slots in candidate validity, and averages stiffness errors over FEM-successful responses.

\begin{table}[t]
\centering
\caption{Crossed ablation of training strategy and edge representation. EOTR with SFT+SMCO is TrussOrbit (Ours). EOTR results reproduce the main-paper policy ablation. Bold indicates the best reported value in each metric column; all ties are highlighted.}
\label{tab:representation-training-ablation}
\small
\setlength{\tabcolsep}{2pt}
\begin{tabular*}{\linewidth}{@{\extracolsep{\fill}}llrrr@{}}
\toprule
\shortstack[l]{Training\\strategy} & \shortstack[l]{Edge\\representation} & \shortstack{Validity\\(\%) $\uparrow$} & \shortstack{NMAE\\$\downarrow$} & \shortstack{NRMSE\\$\downarrow$} \\
\midrule
SFT & VV & 87.45 & 0.2055 & 0.2241 \\
SFT & UV & 89.75 & 0.0824 & 0.1239 \\
SFT & EOTR & 92.64 & 0.0371 & 0.0479 \\
\midrule
SFT+SMCO & VV & 88.31 & 0.1608 & 0.1976 \\
SFT+SMCO & UV & 90.62 & 0.0777 & 0.0891 \\
\shortstack[l]{SFT+SMCO\\(Ours)} & EOTR & \textbf{93.27} & \textbf{0.0354} & \textbf{0.0432} \\
\bottomrule
\end{tabular*}
\end{table}

With SFT, EOTR reaches 0.0479 NRMSE, the lowest among the three representations. It also has higher validity than the other representations. Adding SMCO improves validity and both stiffness errors within each representation, while EOTR remains the strongest under both training strategies.

\subsection{Vertex quantization resolution}
\label{app:quantization-resolution}

We evaluate the stiffness error introduced by vertex-coordinate quantization in EOTR at three grid resolutions. For each structure, we retain the original continuous coordinates from the pre-conversion metadata as the reference geometry and construct its quantized counterpart. Both geometries are evaluated with ae108 under the same physical settings in Section~\ref{app:solver}. The FEM stiffness of the continuous geometry serves as ground truth; the quantized geometry's FEM stiffness is compared against it using the NRMSE and frozen training-set component-wise max--min ranges in Section~\ref{app:metrics}. A grid with $Q$ coordinate levels on $[0,1]$ has step size $1/(Q-1)$.

\begin{table}[t]
\centering
\caption{FEM stiffness error introduced by EOTR vertex quantization relative to the original continuous-coordinate geometry. Entries are the median and 95th percentile of per-structure NRMSE, expressed as percentages and rounded to two decimal places. Bold indicates the lowest error in each metric column.}
\label{tab:quantization-resolution}
\small
\setlength{\tabcolsep}{3pt}
\begin{tabularx}{\linewidth}{@{}>{\raggedright\arraybackslash}Xccc@{}}
\toprule
Coordinate grid & Step size & \shortstack{Median\\NRMSE (\%) $\downarrow$} & \shortstack{95th-percentile\\NRMSE (\%) $\downarrow$} \\
\midrule
257 levels (Q257) & $1/256$ & 0.28 & 0.95 \\
513 levels (Q513) & $1/512$ & 0.15 & 0.48 \\
1,025 levels (Q1025) & $1/1024$ & \textbf{0.08} & \textbf{0.23} \\
\bottomrule
\end{tabularx}
\end{table}

At EOTR's selected coordinate resolution, quantization yields a median NRMSE of 0.08\% and a 95th-percentile NRMSE of 0.23\% (Table~\ref{tab:quantization-resolution}). Refining the grid reduces both typical and upper-tail stiffness errors. The selected resolution therefore preserves the continuous geometry's FEM response more closely than the coarser grids under the common physical evaluator.

\subsection{Best-of-\texorpdfstring{$k$}{k} ablation of SFT and TrussOrbit}
\label{app:best-of-k-ablation}

Table~\ref{tab:best-of-k-ablation} compares SFT and TrussOrbit at candidate budgets $k\in\{1,2,4,8,16,32\}$ using the same test targets, decoding settings, and physical evaluator. For each target, best-of-$k$ selects the candidate with the lowest NRMSE among those passing all structural and FEM checks. Target success is the percentage of requested targets with at least one valid candidate, as defined in Section~\ref{app:metrics}; at $k=1$, it equals candidate validity. NRMSE is averaged over targets with a valid selected response and uses the frozen training-set component-wise max--min ranges. Time is reported per requested target for the full $k$-candidate group: single-candidate ($k=1$) time excludes FEM evaluation, whereas all best-of-$k$ ($k>1$) times include FEM solution time.

\begin{table*}[t]
\centering
\caption{Best-of-$k$ performance of SFT and TrussOrbit. Time is per target at candidate budget $k$ (excluding FEM evaluation at $k=1$ and including FEM solution time for all $k>1$). Bold marks the better value between methods for each metric at the same $k$; all ties are highlighted.}
\label{tab:best-of-k-ablation}
\small
\setlength{\tabcolsep}{2pt}
\begin{tabular*}{\linewidth}{@{\extracolsep{\fill}}crrrrrr@{}}
\toprule
& \multicolumn{3}{c}{SFT} & \multicolumn{3}{c}{SFT+SMCO (Ours)} \\
\cmidrule(lr){2-4}\cmidrule(l){5-7}
$k$ & \shortstack{Time\\(ms/target) $\downarrow$} & \shortstack{Target success\\(\%) $\uparrow$} & NRMSE $\downarrow$ & \shortstack{Time\\(ms/target) $\downarrow$} & \shortstack{Target success\\(\%) $\uparrow$} & NRMSE $\downarrow$ \\
\midrule
1 & \textbf{19.60} & 92.64 & 0.0479 & 20.70 & \textbf{93.27} & \textbf{0.0432} \\
2 & 65.83 & 99.25 & 0.0377 & \textbf{64.25} & \textbf{99.36} & \textbf{0.0346} \\
4 & \textbf{215.60} & \textbf{99.99} & 0.0302 & 235.19 & \textbf{99.99} & \textbf{0.0291} \\
8 & \textbf{525.31} & \textbf{100.00} & 0.0254 & 561.02 & \textbf{100.00} & \textbf{0.0247} \\
16 & 814.57 & \textbf{100.00} & 0.0220 & \textbf{796.71} & \textbf{100.00} & \textbf{0.0187} \\
32 & 1,489.42 & \textbf{100.00} & 0.0195 & \textbf{1,429.24} & \textbf{100.00} & \textbf{0.0172} \\
\bottomrule
\end{tabular*}
\end{table*}

At $k=16$, TrussOrbit reduces best-of-$k$ NRMSE by 15.0\% relative to SFT (with 0.0133 NMAE, 0.0187 NRMSE, 100.00\% target success, and 796.71\,ms/target including FEM solution time). Its accuracy advantage holds across every tested candidate budget. Both methods reach full target success as the budget increases; at the largest budget, TrussOrbit retains lower error with slightly less execution time.

\subsection{Direct-reward control for SMCO}
\label{app:smco-direct-control}

We compare TrussOrbit with a direct-reward control initialized from the same SFT checkpoint to isolate null-slot marginal credit. Both use the SMCO configuration in Table~\ref{tab:rl-implementation-settings} and the same target sampling, physical checks, and validation checkpoint-selection rule. The control retains GSPO, the two-stage group normalization, and both reward channels, replacing marginal contributions with each candidate's own rewards:
\begin{equation}
\mathbf A^{\mathrm{direct}}=\mathcal N\!\left(\mathcal N(\mathbf q)+\lambda_{\mathrm{val}}\mathcal N(\mathbf v^{\mathrm{val}})\right).
\label{eq:supp-direct-advantage}
\end{equation}
Here $\mathcal N(\mathbf z)$ collects the components $\mathcal N_i(\mathbf z)$, and $\mathbf v^{\mathrm{val}}$ collects the binary validity indicators. The direct reward uses $v_i^{\mathrm{val}}$, whereas SMCO's validity margin is $v_i^{\mathrm{val}}/k$ before normalization. Table~\ref{tab:smco-direct-control} reports single-candidate and best-of-16 results, with topology thresholds from Section~\ref{app:multi-solution}.

\begin{table}[t]
\centering
\caption{SMCO marginal-credit ablation against a direct-reward control; both continue from the same SFT checkpoint. $\overline H$ is the mean number of distinct matched topologies per target. Bold indicates the best value in each metric column within each panel; all ties are highlighted.}
\label{tab:smco-direct-control}
\footnotesize
\setlength{\tabcolsep}{2pt}
\renewcommand{\arraystretch}{1.08}
\textbf{(a) Single-candidate results ($k=1$)}\par
\begin{tabularx}{\linewidth}{@{}>{\raggedright\arraybackslash}Xrrr@{}}
\toprule
Training strategy & \shortstack{Validity\\(\%) $\uparrow$} & NMAE $\downarrow$ & NRMSE $\downarrow$ \\
\midrule
SFT+Direct reward & 92.87 & 0.0391 & 0.0471 \\
SFT+SMCO (Ours) & \textbf{93.27} & \textbf{0.0354} & \textbf{0.0432} \\
\bottomrule
\end{tabularx}

\smallskip
\textbf{(b) Best-of-16 results, primary threshold ($\tau=0.05$)}\par
\begin{tabularx}{\linewidth}{@{}>{\raggedright\arraybackslash}Xrrrrr@{}}
\toprule
Strategy & \shortstack{Target\\success (\%) $\uparrow$} & \shortstack{Hit$_{\ge1}$\\(\%) $\uparrow$} & $\overline H$ $\uparrow$ & \shortstack{Hit$_{\ge4}$\\(\%) $\uparrow$} & NRMSE $\downarrow$ \\
\midrule
SFT+Direct reward & \textbf{100.00} & 93.02 & 7.8454 & 83.21 & 0.0354 \\
SFT+SMCO (Ours) & \textbf{100.00} & \textbf{98.68} & \textbf{8.5249} & \textbf{85.43} & \textbf{0.0187} \\
\bottomrule
\end{tabularx}

\smallskip
\textbf{(c) Best-of-16 topology sensitivity ($\tau=0.10$)}\par
\begin{tabularx}{\linewidth}{@{}>{\raggedright\arraybackslash}Xrrr@{}}
\toprule
Training strategy & Hit$_{\ge1}$ (\%) $\uparrow$ & $\overline H$ $\uparrow$ & Hit$_{\ge4}$ (\%) $\uparrow$ \\
\midrule
SFT+Direct reward & \textbf{99.99} & 10.3543 & 92.43 \\
SFT+SMCO (Ours) & \textbf{99.99} & \textbf{12.7586} & \textbf{96.27} \\
\bottomrule
\end{tabularx}
\end{table}

With one candidate per target, TrussOrbit lowers NRMSE from 0.0471 to 0.0432 relative to the direct-reward control. It also improves candidate validity and NMAE. Under matched training settings, marginal credit improves performance beyond the shared rewards and policy-update rule.

With best-of-16 selection, TrussOrbit lowers NRMSE from 0.0354 to 0.0187 relative to the direct-reward control. Both methods produce a valid response for every target, while TrussOrbit more often meets the primary stiffness threshold and provides more distinct matched alternatives. Its matched-topology advantage persists at the relaxed threshold even when the single-hit rates tie.

\subsection{Additional qualitative comparisons}
\label{app:qualitative-comparisons}

\begin{figure*}[t]
\centering
\includegraphics[width=\linewidth,height=0.9\textheight,keepaspectratio]{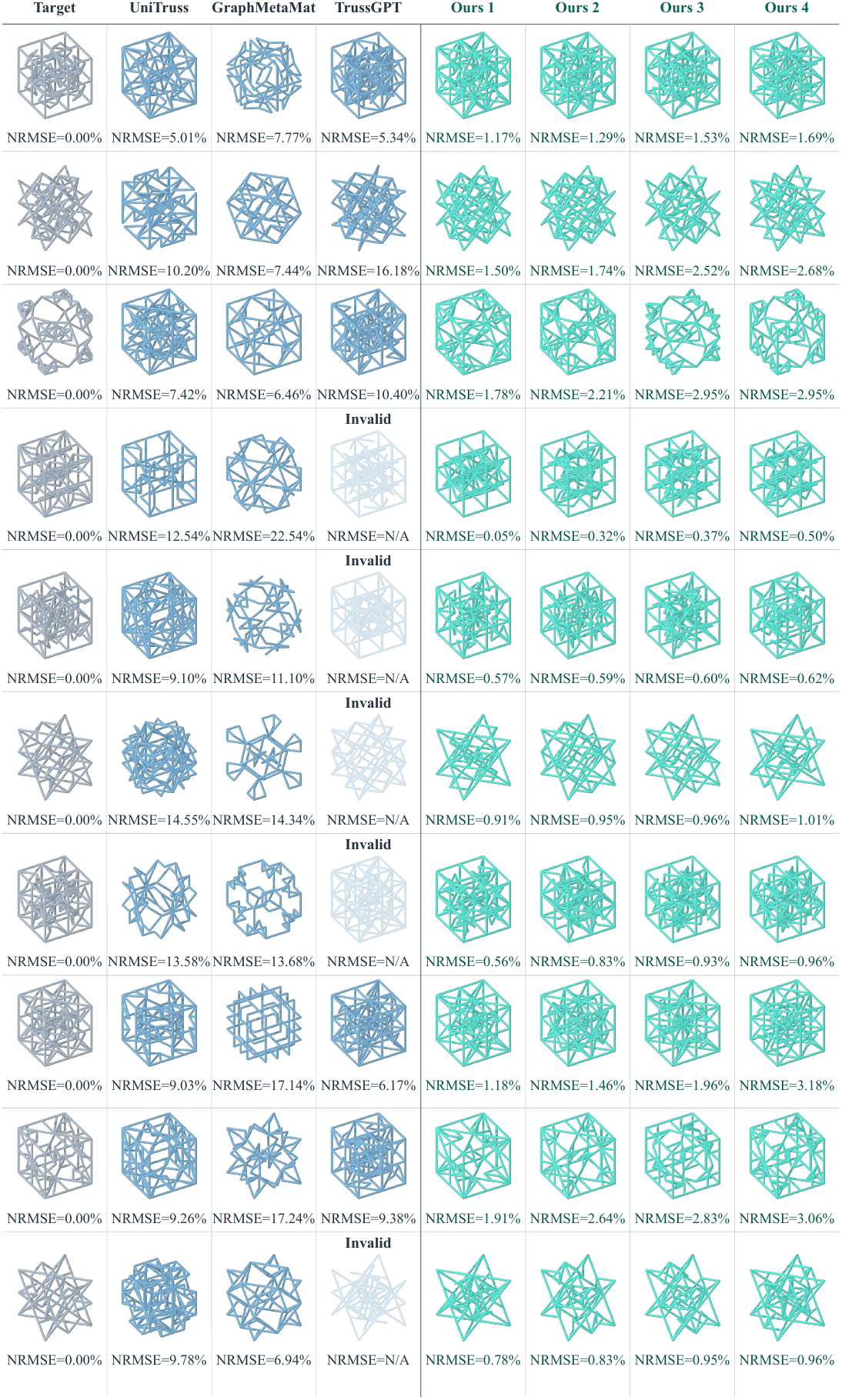}
\caption{Additional inverse-design comparisons on ten target stiffnesses. Ours 1--4 show four TrussOrbit candidates per target. Labels report NRMSE; not applicable (N/A) denotes outputs marked invalid.}
\label{fig:supp-qualitative-comparison}
\end{figure*}

Across the selected targets in Figure~\ref{fig:supp-qualitative-comparison}, the displayed TrussOrbit candidates span 0.05--3.18\% NRMSE. They exhibit different internal connectivity while closely matching the same target stiffness. The displayed baseline outputs have larger stiffness deviations or fail the validity checks.

\subsection{Failure cases}
\label{app:failure-cases}

\begin{figure*}[t]
\centering
\includegraphics[width=\linewidth]{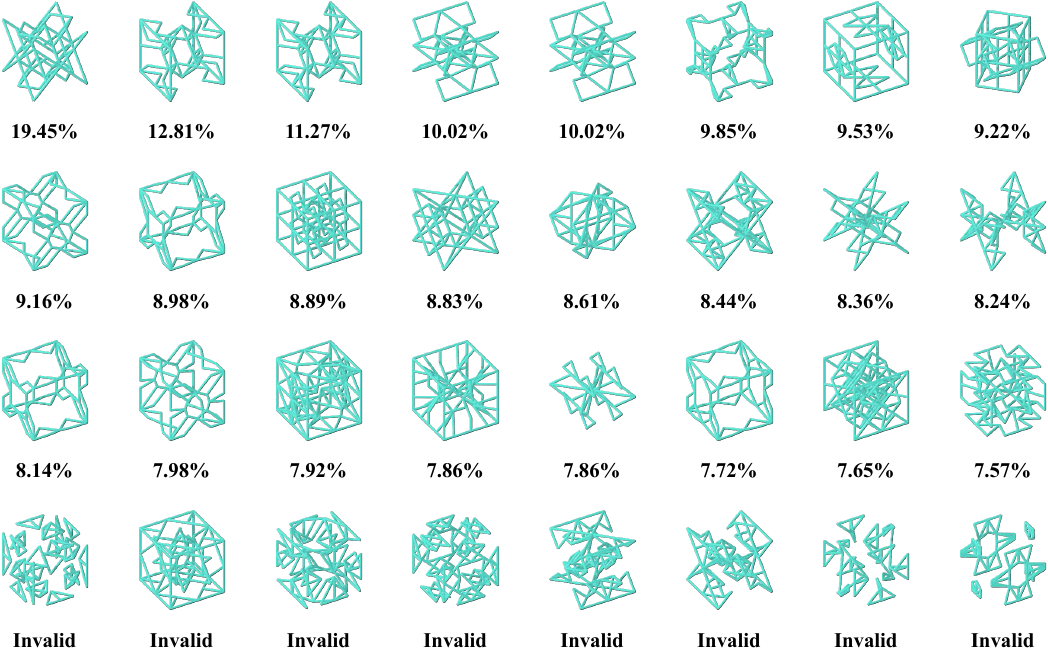}
\caption{Failure cases produced during inverse reconstruction with TrussOrbit. The upper rows show structurally valid candidates with stiffness mismatches; labels report NRMSE. The bottom row shows disconnected candidates that fail structural checks.}
\label{fig:supp-failure-cases}
\end{figure*}

Figure~\ref{fig:supp-failure-cases} illustrates failure cases produced by TrussOrbit during inverse reconstruction. Some outputs pass the structural checks but deviate from the requested stiffness, showing that validity alone does not ensure an accurate response. Other outputs have disconnected topology and fail the structural checks required for FEM evaluation.

\end{document}